\documentclass[11pt]{article}
\usepackage[T1]{fontenc}
\usepackage{lmodern}
\usepackage[margin=1in]{geometry}
\usepackage{setspace}
\usepackage{microtype}
\usepackage{amsmath,amssymb,amsthm,mathtools}
\usepackage{graphicx,booktabs}
\usepackage[authoryear,round]{natbib}

\usepackage{xcolor}
\definecolor{darkgreen}{rgb}{0,0.35,0.15}
\usepackage[colorlinks=true,linkcolor=darkgreen,citecolor=darkgreen,urlcolor=darkgreen,bookmarksnumbered=true,pdftitle={Minimax Universal Encoder Libraries}]{hyperref}
\usepackage{algorithm}
\usepackage[noend]{algpseudocode}
\usepackage{indentfirst}
\usepackage{enumitem}
\setlist[itemize]{leftmargin=1.5em,itemsep=2pt,topsep=4pt}
\usepackage{titling}
\predate{}
\postdate{}
\usepackage{authblk}

\usepackage{caption}
\newtheorem{theorem}{Theorem}
\newtheorem{lemma}[theorem]{Lemma}
\theoremstyle{remark}
\newtheorem{remark}[theorem]{Remark}

\title{\LARGE\bfseries Minimax Universal Encoder Libraries}

\author[1,*]{Dier Tang}
\author[2,*]{Zhekai Liu}
\author[3]{Jiaxu Zhou}
\author[4]{Yuan Xinjie}

\affil[1]{Department of Mathematics, The University of Hong Kong.}
\affil[2]{Department of Systems Engineering and Engineering Management, The Chinese University of Hong Kong.}
\affil[3]{Department of Mathematical Science, Tsinghua University.}
\affil[4]{Shenzhen International Graduate School, Tsinghua University.}

\date{}

\begin{document}

\maketitle
\begingroup
\renewcommand{\thefootnote}{\fnsymbol{footnote}}
\footnotetext[1]{Correspondence to Dier Tang (\href{mailto:tangde_math@connect.hku.hk}{\texttt{tangde\_math@connect.hku.hk}}) and Zhekai Liu (\href{mailto:zkliu@se.cuhk.edu.hk}{\texttt{zkliu@se.cuhk.edu.hk}}).}
\endgroup

\begin{abstract}
The same data often serve many downstream tasks, yet under a limited information budget, an encoder trained for one task may discard information that another needs. We study universal encoder libraries, which hold a small number of encoders and use the best one when the task is revealed. Our objective is to minimize the worst-case excess log loss across tasks. Before training any encoder, we group the tasks by a sharing cost that bounds the added loss, and bound the number of encoders needed. Each encoder is then computed by linear programming with a provably vanishing optimality gap. A new task can reuse an encoder with a guaranteed probability. Otherwise, reweighting what the library has learned can serve exponentially more tasks than the encoders alone. Fine-tuning is needed only when both fail, and for i.i.d. tasks, the $n$-th new task requires it with probability $o(1/n)$ under a mild condition. Simulations validate our main theorems and closely match the theoretical predictions. On image and census data, our method reaches every target loss with the fewest encoders, on average $30\%$ and $26\%$ fewer than the best existing method. It serves $88\%$ of the new tasks without changing the library.
\end{abstract}

\vspace{0.6em}

\section{Introduction}
\label{sec: Introduction}

In representation learning \citep{bengio2013}, the same data often serve multiple downstream tasks, and storing or transmitting them requires compression \citep{dubois2021}. When the task is known in advance, a single tailored encoder suffices. When it is not, an ideal compression scheme would be \emph{universal}, performing well on whichever task arises. Yet under a limited information budget, as in the information bottleneck \citep{tishby1999}, a single encoder generally cannot achieve this \citep{stiles2026}, because the information kept for one task leaves less room for the others. We therefore ask whether a small library of encoders can serve all tasks, selecting the best one once the task is revealed.

\begin{figure}[t]
\centering
\includegraphics[width=\linewidth]{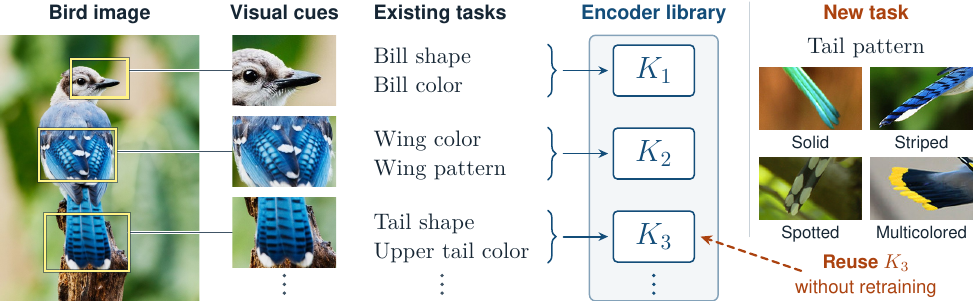}
\caption{An encoder library for bird attributes. The tasks of predicting tail shape and upper tail color share encoder $K_3$. As the dashed arrow shows, the new task of predicting tail pattern can reuse $K_3$ without retraining. The four tail crops are from CUB-200-2011 \citep{wah2011}.}
\label{fig: bird}
\end{figure}

For example, a remote camera can send little information per photograph over its satellite link \citep{whytock2023}, while new questions about the photographs keep arising, such as which species appear and how many animals there are \citep{norouzzadeh2018}. In a library for such photographs (Figure~\ref{fig: bird}), tasks that rely on similar details share an encoder, which can also serve a closely related new task without retraining. In contrast, existing methods rely on training to decide which tasks belong together \citep{standley2020,fifty2021,ostapenko2024}, and training on the average loss can mask poorly served tasks. For a new task, they train an additional expert \citep{aljundi2017} or search for a combination of existing modules \citep{huang2023}, without guaranteeing the resulting performance.

A universal library must serve every task well, not only the average one. We therefore take a minimax approach, choosing $L$ encoders to minimize the loss of the worst-served task when each task uses its best encoder. To decide which tasks share an encoder, we introduce the \emph{sharing cost} $\gamma_{jc}=I(X;Y_j\mid Y_c)$, where $X$ is the data and $Y_j$ is the label of task $j$. It upper-bounds the additional loss of serving task $j$ with an encoder designed for task $c$, so tasks can be grouped with a minimax guarantee before any encoder is trained. When a new task arrives, the library first tries to reuse an existing encoder, then reweights what it has learned, and fine-tunes or adds one encoder only when both miss the target loss.

Our main contributions are as follows.
\begin{itemize}
\item \textbf{Building the Library.} The tasks are grouped before any encoder is trained, with a bounded sharing gap (Theorem~\ref{prop:group}) and lower and upper bounds on the number of encoders (Theorem~\ref{thm:size}). The encoder of each group is computed by linear programming, and its optimality gap is bounded at every step and converges to zero (Theorem~\ref{thm:grouplp}). Combining these results, the full algorithm reaches any achievable target loss with few encoders (Algorithm~\ref{alg:library}).

\item \textbf{Generalization and Transfer.} We show that a deployed library can be reused for a new task with a guaranteed probability (Theorem~\ref{thm:reuse}). When reuse fails, reweighting can serve exponentially more tasks than the encoders alone (Theorem~\ref{thm:reweight}). The probability that the $n$-th new task requires fine-tuning never increases with $n$, and is $o(1/n)$ under a mild condition (Theorem~\ref{thm:transfer}). Combining these steps, the full algorithm keeps every task, existing or new, within the target loss (Algorithm~\ref{alg:extend}).

\item \textbf{Numerical Experiments.} Simulations validate our main theorems and closely match the theoretical predictions (Section~\ref{sec: Validating the Theory}). Compared with existing methods on image and census data, our method reaches every target loss with the fewest encoders, and serves the worst task best with the same number of encoders (Section~\ref{sec: Building a Library}). It also generalizes well, serving most of the new tasks without changing the library, and such changes become rarer as more tasks arrive (Section~\ref{sec: Serving New Tasks}).
\end{itemize}

The rest of this paper is organized as follows. Section~\ref{sec: Problem Setup} formulates the problem. Section~\ref{sec: Building the Library} shows how to build a library, and Section~\ref{sec: Generalization and Transfer to New Tasks} shows how it serves new tasks. Section~\ref{sec: Numerical Experiments} presents the numerical experiments, Section~\ref{sec: Related Work} discusses related work, and Section~\ref{sec: Conclusion} concludes the paper. The proofs, the algorithmic details, and additional results are in the appendix.

\section{Problem Setup}
\label{sec: Problem Setup}

Throughout, all random variables take finitely many values, all logarithms are natural, and information is measured in nats. Appendix~\ref{sec: Notation} lists the main symbols.

Let $\mathcal{P}(\mathcal{X})$ be the set of distributions on a finite set $\mathcal{X}$. The data $X$ have distribution $P_X\in\mathcal{P}(\mathcal{X})$, with $P_X(x)>0$ for all $x\in\mathcal{X}$. There are $T$ tasks, and task $j\in[T]$ predicts a label $Y_j$ and is specified by the conditional probability $P_{Y_j|X}$. An \emph{encoder} $K$ is a conditional probability $P_{U|X}$ that maps $X$ to an output $U$. Under an information budget $R>0$, the set of feasible encoders is
\begin{equation}
\label{eq:feasible}
\mathcal{K}_{R} = \big\{K = P_{U|X}: \ I_K(U;X) \le R \big\},
\end{equation}
where $I_K(U;X)$ is the mutual information between $X$ and the output $U$ of the encoder $K$. The encoder observes only $X$, so $U$ and $Y_j$ are conditionally independent given $X$ for every task $j$.

Each task predicts its label from the encoder output $U$. The data $X$ contain $I(X;Y_j)$ nats of information about $Y_j$, and $U$ keeps $I_K(U;Y_j)$ of them. The \emph{excess loss} of task $j$ under the encoder $K$ is the information lost,
\begin{equation}\label{eq:loss}
\ell_j(K)=I(X;Y_j)-I_K(U;Y_j)=I_K(X;Y_j\mid U).
\end{equation}
It is nonnegative, and it is zero exactly when $U$ keeps all the information about $Y_j$. It also equals the increase in the smallest expected log loss when $Y_j$ is predicted from $U$ instead of $X$. For a single task, minimizing $\ell_j(K)$ over $K \in \mathcal{K}_{R}$ is the information bottleneck problem \citep{tishby1999}.

A \emph{library} consists of $L$ encoders $K_1,\dots,K_L\in\mathcal{K}_{R}$, where $L \le T$. Once a task is revealed, it uses the encoder with the smallest excess loss. A universal library performs well on whichever task is revealed, so we minimize the loss of the worst task. The \emph{minimax value} at budget $R$ is
\begin{equation}
\label{eq:val}
V^{(L)}(R) = \min_{K_1, \dots, K_L \in \mathcal{K}_{R}} \ \max_{j \in [T]}\ \min_{i \in [L]} \ \ell_j(K_i).
\end{equation}
The value $V^{(L)}(R)$ is nonincreasing in $L$, since adding an encoder to a library never raises the loss of any task. When $L=T$, every task has a dedicated encoder. We call $V^{(L)}(R)-V^{(T)}(R) \ge 0$ the \emph{sharing gap}, which is the loss added when the tasks share $L$ encoders.

\section{Building the Library}
\label{sec: Building the Library}

A library splits the tasks into at most $L$ groups, each with its own encoder. For a nonempty group $S\subseteq[T]$, the best shared encoder has worst-task loss
\begin{equation}\label{eq:group}
V_S(R)=\min_{K\in\mathcal{K}_{R}}\ \max_{j\in S}\ \ell_j(K),
\end{equation}
so the minimax value \eqref{eq:val} can be written as
\begin{equation}\label{eq:partition}
V^{(L)}(R)=\min_{\pi\in\Pi_L}\ \max_{S\in\pi}\ V_S(R),
\end{equation}
where $\Pi_L$ is the set of partitions of $[T]$ into at most $L$ groups. Building a library thus amounts to grouping the tasks and computing one encoder for each group. Section~\ref{sec: Grouping the Tasks} groups the tasks by a cost that involves no encoder, and bounds the sharing gap and the number of encoders needed. Section~\ref{sec: Computing the Encoder of a Group} computes the encoder of each group by linear programming. Section~\ref{sec: The Full Algorithm} gives the full algorithm.

\subsection{Grouping the Tasks}
\label{sec: Grouping the Tasks}

Tasks that rely on the same information about $X$ can share an encoder. Since each loss involves a single label, we may take the labels to be conditionally independent given $X$. The \emph{sharing cost} of serving task $j$ with an encoder designed for task $c$ is
\begin{equation}
\label{eq:gamma}
\gamma_{jc} = I(X;Y_j \mid Y_c),
\end{equation}
the information that $X$ holds about $Y_j$ beyond $Y_c$. Since $U$ depends only on $X$, the chain rule of mutual information gives, for every encoder $K$,
\begin{equation}\label{eq:share}
\ell_j(K)=I_K(X;Y_j\mid U)\le I_K(X;Y_c\mid U)+I(X;Y_j\mid Y_c)=\ell_c(K)+\gamma_{jc}.
\end{equation}
An encoder that is good for task $c$ is thus good for every task $j$ with small $\gamma_{jc}$. We select a set $C\subseteq[T]$ of at most $L$ tasks as centers, and every other task uses the encoder of its nearest center. By \eqref{eq:share}, the sharing gap is at most the largest cost from a task to its center. Minimizing this cost over the centers gives
\begin{equation}
\label{eq:radius}
\rho^*_L=\min_{\substack{C\subseteq[T]\\ |C|\le L}}\ \max_{j\in[T]}\ \min_{c\in C}\ \gamma_{jc}.
\end{equation}
With $\gamma_{jc}$ as the cost of assigning task $j$ to center $c$, \eqref{eq:radius} is an $L$-center problem \citep{gonzalez1985}. It serves as a surrogate for the choice of groups in \eqref{eq:partition}, and requires no encoder. Appendix~\ref{sec: Choosing the Centers} gives an exact algorithm for the optimal centers.

\begin{theorem}[Bound on the sharing gap]
\label{prop:group}
For every $L \le T$ and every budget $R > 0$,
\begin{equation}
\label{eq:guarantee}
0 \le V^{(L)}(R) - V^{(T)}(R) \le \rho^*_L.
\end{equation}
\end{theorem}

The proof is in Appendix~\ref{sec: Proof Grouping}. The bound $\rho^*_L$ is known before any encoder is trained. Moreover, it does not depend on $R$, so it holds uniformly over all budgets. To keep the sharing gap at most $\varepsilon$, it thus suffices to use the smallest $L$ with $\rho^*_L \le \varepsilon$.

Theorem~\ref{prop:group} fixes the number of encoders and bounds the sharing gap. We now fix a target loss instead, and ask how many encoders are needed to reach it. Tasks can share an encoder when they are similar or when each of them needs little information, and both reasons decrease this number. For a target loss $\delta \ge V^{(T)}(R)$, we denote the smallest number of encoders by
\begin{equation}\label{eq:size}
L^*(\delta,R) = \min \big\{L:\ V^{(L)}(R) \le \delta \big\}.
\end{equation}
We now give a lower bound and an upper bound on $L^*(\delta,R)$. Both are computed directly from $P_X$ and the conditional probabilities $P_{Y_j|X}$, without training any encoder.

For a task subset $A \subseteq [T]$, let $Y_A = (Y_j)_{j\in A}$ be the labels of its tasks. The upper bound uses the encoder $K^{A}_{R}$, which draws labels $\widetilde Y_A\sim P_{Y_A|X}$. It outputs them with probability $\min\{1,R/I(X;Y_A)\}$ and nothing otherwise, so $K^{A}_{R} \in \mathcal{K}_{R}$. For a collection $\mathcal{A}$ of task subsets, let $B_{\mathcal{A}}(\delta,R) = \big\{j \in [T]:\ \min_{A \in \mathcal{A}} \, \ell_j(K^{A}_{R}) > \delta \big\}$ be the tasks that miss the target $\delta$ under all these encoders. Define
\begin{equation}
\label{eq:Nlower}
N^{-}(\delta,R) = \max_{A \subseteq [T]} \left \lceil \frac{I(X;Y_A) - |A| \, \delta}{R} \right \rceil,
\qquad
N^{+}(\delta,R) = \min_{|\mathcal{A}| \le T} \big\{|\mathcal{A}| + |B_{\mathcal{A}}(\delta,R)|\big\}.
\end{equation}

\newpage
\begin{theorem}[Number of encoders]
\label{thm:size}
For every budget $R>0$ and every target $\delta \ge V^{(T)}(R)$,
\begin{equation}\label{eq:number}
N^{-}(\delta,R) \le L^*(\delta,R) \le N^{+}(\delta,R) \le T.
\end{equation}
All inequalities can hold with equality.
\end{theorem}

The proof is in Appendix~\ref{sec: Proof Size}, together with sharper bounds (Theorem~\ref{thm:sharper}). The lower bound compares budgets. To keep every loss in $A$ at most $\delta$, the tasks in $A$ need a total budget of at least $I(X;Y_A)-|A|\,\delta$, and each encoder has a budget of $R$. The upper bound counts the encoders of a library that reaches the target. This library has the encoder $K^{A}_{R}$ for each $A\in\mathcal{A}$, and a dedicated encoder for each task in $B_{\mathcal{A}}(\delta,R)$. The two reasons for sharing an encoder keep it small. Several tasks that need little information fit into one encoder, and their labels also serve other tasks with small sharing costs.

Every choice of $A$ in \eqref{eq:Nlower} already gives a lower bound on $L^*(\delta,R)$, and every choice of $\mathcal{A}$ gives an upper bound. Appendix~\ref{sec: Computing the Bounds} gives a greedy algorithm for choosing $A$ and $\mathcal{A}$.

\subsection{Computing the Encoder of a Group}
\label{sec: Computing the Encoder of a Group}

For a given group $S$, we now solve \eqref{eq:group}. An encoder $K$ with outputs $m\in[M]$ is determined by the probabilities $P_U(m)$ and the posteriors $q_m=P_{X|U=m}$, which satisfy $\sum_{m}P_U(m)\,q_m=P_X$. The information and the losses of $K$ are
\begin{equation}\label{eq:linear}
I_K(U;X)=\sum_{m=1}^M P_U(m)\,D_{\mathrm{KL}}(q_m\,\|\,P_X), \qquad \ell_j(K)=\sum_{m=1}^M P_U(m)\,I(X;Y_j\mid U=m).
\end{equation}

For a fixed pool of posteriors $q_1,\dots,q_M$, \eqref{eq:group} becomes an optimization over $P_U$ alone,
\begin{equation}
\label{eq:groupLP}
\begin{aligned}
\widehat V_S(R)=\min_{P_U}\ \max_{j\in S}\ &\sum_{m=1}^M P_U(m)\,I(X;Y_j\mid U=m)\\
\text{s.t.} \quad \ &\sum_{m=1}^M P_U(m)\,q_m=P_X, \\ & \sum_{m=1}^M P_U(m)\,D_{\mathrm{KL}}(q_m\,\|\,P_X)\le R.
\end{aligned}
\end{equation}
The value $\widehat V_S(R)$ depends on the pool. It is the worst-task loss of the best encoder built from these posteriors, while $V_S(R)$ in \eqref{eq:group} allows arbitrary posteriors. We call $\widehat V_S(R)-V_S(R)\ge0$ the \emph{optimality gap}, which can only decrease as the pool grows. Since both quantities in \eqref{eq:linear} are linear in $P_U$, \eqref{eq:groupLP} is a linear program, and its solution gives the encoder $P_{U|X}(m\mid x)=P_U(m)\,q_m(x)/P_X(x)$. The pool starts with $P_X$ and all point masses on $\mathcal{X}$, so \eqref{eq:groupLP} is always feasible.

To update the pool of posteriors, consider the dual of \eqref{eq:groupLP},
\begin{equation}\label{eq:dual}
\begin{aligned}
\max_{\lambda\ge0,\,\mu\ge0,\,\nu}\ &\sum_{x\in\mathcal{X}}\nu(x)\,P_X(x)-\mu R\\
\text{s.t.}\quad\ &\sum_{j\in S}\lambda_j\,I(X;Y_j\mid U=m)+\mu\,D_{\mathrm{KL}}(q_m\,\|\,P_X)\ge\sum_{x\in\mathcal{X}}\nu(x)\,q_m(x),\quad m\in[M],\\
&\sum_{j\in S}\lambda_j=1.
\end{aligned}
\end{equation}
At an optimal solution $(\lambda,\mu,\nu)$, the weight $\lambda_j$ is positive only if task $j$ has the largest loss in the group. All other tasks have $\lambda_j = 0$, and the encoder remains optimal without them. Each posterior in the pool gives one constraint, and a posterior $q \in \mathcal{P}(\mathcal{X})$ violates its constraint by
\begin{equation}
\label{eq:reduced}
\Delta(q) = \sum_{x \in \mathcal{X}} \nu(x) \, q(x) - \sum_{j \in S} \lambda_j \, I_q(X;Y_j) - \mu \, D_{\mathrm{KL}}(q \, \| \, P_X),
\end{equation}
where $I_q(X;Y_j)$ is the mutual information when $X\sim q$. If $\Delta(q)>0$, adding $q$ to the pool can lower the loss. We solve \eqref{eq:groupLP} again with the enlarged pool and repeat until no such posterior is found. This column generation procedure \citep{lubbecke2005} is detailed in Appendix~\ref{sec: Column Generation}. The largest violation also bounds the optimality gap.

\begin{theorem}[Bound on the optimality gap]\label{thm:grouplp}
For every nonempty group $S$ of tasks and every budget $R > 0$,
\begin{equation}
\label{eq:gap}
0 \le \widehat V_S(R)-V_S(R) \le \max_{q \in \mathcal{P}(\mathcal{X})} \Delta(q).
\end{equation}
If each step adds a maximizer of $\Delta(q)$ to the pool, then $\max_{q} \Delta(q) \to 0$, and hence $\widehat V_S(R) \to V_S(R)$ as the number of steps grows.
\end{theorem}

The proof is in Appendix~\ref{sec: Proof Gap}.

\subsection{The Full Algorithm}
\label{sec: The Full Algorithm}

\noindent
\begin{minipage}[t]{0.43\linewidth}
\setlength{\parindent}{1.5em}
\vspace{0pt}
\noindent Algorithm~\ref{alg:library} builds a library for a target loss $V^{(T)}(R)\le\delta<\max_{j}I(X;Y_j)$. No library reaches a smaller target, and every library reaches a larger one. Every encoder is computed as in Section~\ref{sec: Computing the Encoder of a Group}, by adding maximizers of $\Delta$ to the pool until $\Delta(q)\le\varepsilon$ for a small tolerance $\varepsilon$ (Algorithm~\ref{alg:column}).

Its two stages follow the two reasons for sharing an encoder in Section~\ref{sec: Grouping the Tasks}. The first stage groups similar tasks. It starts from $N^{-}(\delta,R)$ groups, since fewer cannot reach the target, and increases $L$ until every group does. If no $L$ succeeds, it takes the library behind $N^{+}(\delta,R)$, which uses both reasons. The second stage merges groups that fit into one encoder even though their tasks are not similar.
\end{minipage}\hfill
\begin{minipage}[t]{0.55\linewidth}
\vspace{-1.1em}
\begin{algorithm}[H]
\caption{Building a library}\label{alg:library}
\begin{algorithmic}[1]
\Require $P_X$, $\{P_{Y_j|X}\}_{j\in[T]}$, $R$, $\delta$, $\varepsilon$
\State Compute $\gamma_{jc}$ for every $j,c \in [T]$ from \eqref{eq:gamma}
\State Compute $N^{-}(\delta,R)$, $N^{+}(\delta,R)$ from \eqref{eq:Nlower}
\For{$L=N^{-}(\delta,R),\dots,N^{+}(\delta,R)$}
  \State $C\gets$ centers attaining $\rho^*_L$ in \eqref{eq:radius}
  \State $S_c\gets\{j:\ c$ is the nearest center of $j\}$
    \Repeat{} for each $c\in C$
    \State Solve \eqref{eq:groupLP} for $S_c$
    \State Add $q \in \arg \max \Delta(q)$ in \eqref{eq:reduced} to the pool
  \Until{$\Delta(q)\le\varepsilon$}
  \State \textbf{if} $\max_{c\in C}\widehat V_{S_c}(R)\le\delta$ \textbf{then break}
\EndFor
\State \textbf{if} no $L$ succeeds \textbf{then} use the library of $N^{+}(\delta,R)$
\While{$\min_{S\neq S'}\widehat V_{S\cup S'}(R)\le\delta$}
  \State $(S,S')\gets\arg\min_{S\neq S'}\widehat V_{S\cup S'}(R)$
  \State $S\gets S\cup S'$, remove $S'$
\EndWhile
\State \Return the groups and their encoders
\end{algorithmic}
\end{algorithm}
\end{minipage}

\medskip
The returned library $K_1,\dots,K_{L'}$ satisfies
\begin{equation}\label{eq:algorithm}
\max_{j\in[T]}\ \min_{i\in[L']}\ \ell_j(K_i)\le\delta
\qquad\text{and}\qquad
N^{-}(\delta,R) \le L'\le N^{+}(\delta, R).
\end{equation}
Every group reaches the target before and after merging, which gives the first inequality. The lower bound on $L'$ then follows from Theorem~\ref{thm:size}, and the upper bound holds because merging only reduces the number of groups. This range is known before any encoder is trained, and the library is the smallest possible when $N^{-}(\delta,R)=N^{+}(\delta,R)$.

The algorithm also computes few encoders. The sharing costs, the centers, and the two bounds require none. The first stage computes at most $L$ encoders at each $L$, and merging $L$ groups requires at most $(L-1)^2$ more. The total is $O(T^2)$, while enumerating the partitions in \eqref{eq:partition} involves all $2^T-1$ groups.

\section{Generalization and Transfer to New Tasks}
\label{sec: Generalization and Transfer to New Tasks}

After a library is deployed, new tasks keep arriving, and retraining it for each of them is costly. We now ask how well a library built for $T$ tasks serves a task that it has never seen. Let the deployed encoders $K_1,\dots,K_{L'}$ be built with the target loss $\delta$ as in Section~\ref{sec: Building the Library}, so every existing task has a loss of at most $\delta$.

Let task $\tau$ be a new task, with label $Y_\tau$ specified by $P_{Y_\tau|X}$. Assume $V_{\{\tau\}}(R)\le\delta$, since otherwise no encoder in $\mathcal{K}_R$ reaches the target for it. The new task uses the encoder with the smallest loss, as in Section~\ref{sec: Problem Setup}, so its loss under the library is $\min_{i} \ell_\tau(K_i)$.

\begin{figure}[t]
\centering
\includegraphics[width=\linewidth]{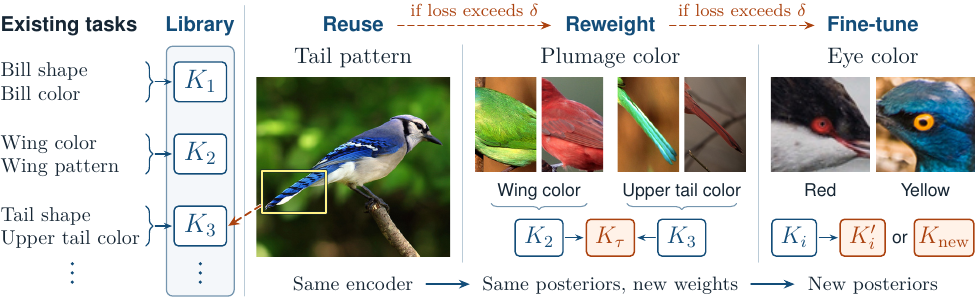}
\caption{Serving three new tasks by reusing, reweighting, and fine-tuning. The images are from CUB-200-2011 \citep{wah2011}.}
\label{fig: transfer}
\end{figure}

Figure~\ref{fig: transfer} shows the three steps, which we try in turn until the loss is at most $\delta$. Sections~\ref{sec: Generalization without Retraining}--\ref{sec: Transfer by Fine-Tuning} show when reuse suffices, how much reweighting can help, and how often fine-tuning is needed. Section~\ref{sec: Serving a Sequence of New Tasks} combines these steps into an algorithm that serves new tasks one after another without forgetting any earlier task.

\subsection{Generalization without Retraining}
\label{sec: Generalization without Retraining}

A library serves a new task well when it already serves a similar one. If $K_i$ serves task $j$, then $\ell_\tau(K_i) \le \ell_j(K_i) + \gamma_{\tau j}$ by \eqref{eq:share}. The new task can thus reuse $K_i$ if some existing task $j$ satisfies
\begin{equation}
\label{eq:reuse}
\ell_j(K_i) + \gamma_{\tau j} \le \delta,
\end{equation}
that is, if its sharing cost to task $j$ is at most the room that task $j$ leaves below $\delta$.

The target is always reached when $Y_\tau$ is a coarser version of an existing label $Y_j$, that is, $Y_\tau=f(Y_j)$ for a function $f$ that merges classes. Predicting $Y_j$ then also predicts $Y_\tau$, and the data processing inequality gives $\ell_\tau(K_i) \le \ell_j(K_i) \le \delta$ for the encoder $K_i$ that serves task $j$.

We now bound how often a new task exceeds the target $\delta$. This depends on how many tasks actually determine the library. We call a task \emph{essential} if removing it changes the library that Algorithm~\ref{alg:library} builds. This definition is inspired by support vector machines, which are determined by their support vectors and would not change without the other data points \citep{cortes1995}. A library with few essential tasks is stable, since removing any other task leaves it unchanged, and stability is known to imply generalization \citep{bousquet2002}. The next theorem makes this precise for new tasks.

\begin{theorem}[Probability of reuse]
\label{thm:reuse}
Suppose that the new task $\tau$ and the $T$ existing tasks are drawn independently from a task distribution $\mathcal{D}$, and let $k$ be the number of essential tasks among these $T+1$ tasks. Then,
\begin{equation}
\label{eq:generalization}
\Pr \nolimits_{\mathcal{D}} \Big(\min_{i \in [L']} \ \ell_\tau(K_i) > \delta \Big) \le \frac{\mathbb{E}_{\mathcal{D}}[k]}{T+1}.
\end{equation}
Equality can hold for every $T$.
\end{theorem}

The proof is in Appendix~\ref{sec: Proof Reuse}. The right-hand side is the probability that the library changes when one of the $T+1$ tasks is removed uniformly at random. It is small when the tasks fall into a few groups of similar tasks, since most of them can typically be removed without changing the library. The similarity that makes a small library possible can also make it generalizable. The bound can be estimated before any new task arrives, by removing each existing task in turn to count the essential ones. Theorem~\ref{thm:reuse} extends a classical bound on support vector machines \citep{vapnik1995} from data points to tasks.

\subsection{Transfer by Reweighting}
\label{sec: Transfer by Reweighting}

When a new task exceeds the target loss $\delta$, we transfer what the library has learned to this task. As shown in Section~\ref{sec: Computing the Encoder of a Group}, an encoder consists of posteriors $q_m=P_{X|U=m}$ and weights $P_U(m)$. \emph{Reweighting} keeps the posteriors, which describe only what each output reveals about $X$, and chooses new weights for the new task. The library itself stays unchanged, and the new task stores only its own weights.

Let the pool $q_1,\dots,q_M$ contain all posteriors learned so far, including those of every deployed encoder. No posterior is ever deleted, even when an encoder changes. The best weights for the new task solve the linear program \eqref{eq:groupLP} with $S=\{\tau\}$, and give an encoder $K_\tau$ with the loss $\widehat V_{\{\tau\}}(R)$. Every deployed encoder is one choice of these weights, and every choice is an encoder in $\mathcal{K}_R$, hence
\begin{equation}
\label{eq:between}
V_{\{\tau\}}(R) \le \widehat V_{\{\tau\}}(R) \le \min_{i \in [L']} \ \ell_\tau(K_i).
\end{equation}
We now compare reweighting with both sides, starting with the deployed encoders.

Reweighting can serve far more tasks than the deployed encoders do directly. For example, let $X$ show one of $d$ body parts of a bird, and let a task need either the color or the shape of each part. Take one encoder that records the part and its color, and another that records the part and its shape. Reweighting them serves all of these $2^d$ tasks, while without reweighting, the number of encoders $L$ must grow exponentially in $d$ to reduce the loss.

\begin{theorem}[Power of reweighting]
\label{thm:reweight}
For every $R > 0$ and $d \ge 1$, there are $2^d$ tasks such that
\begin{enumerate}[label=(\roman*), wide=0pt, nosep]
\item with reweighting, two encoders in $\mathcal{K}_R$ achieve $\ell_j(K) = 0$ for every $j \in [2^d]$,
\item without reweighting, this requires $2^d$ encoders, and any $L\ge2$ encoders $K_1,\dots,K_L\in\mathcal{K}_R$ satisfy
\[
\max_{j \in [2^d]} \ \min_{i \in [L]} \ \ell_j(K_i) \ge R \left( \frac{1}{2} - \sqrt{\frac{\log L}{2d}} \right).
\]
\end{enumerate}
\end{theorem}

The proof is in Appendix~\ref{sec: Proof Reweight}.

We now ask how far reweighting is from the best encoder for $\tau$. The difference comes from using only the learned posteriors, and we call it the \emph{transfer gap}. By Theorem~\ref{thm:grouplp} with $S = \{\tau\}$,
\begin{equation}
\label{eq:transfergap}
0 \le \widehat V_{\{\tau\}}(R) - V_{\{\tau\}}(R) \le \max_{q \in \mathcal{P}(\mathcal{X})} \Delta(q).
\end{equation}
If $\max_{q}\Delta(q)=0$, reweighting is as good as an encoder built for $\tau$ from scratch. If $\max_{q}\Delta(q)>0$, the maximizer is a posterior that the pool still lacks, and adding it can lower the loss.

\subsection{Transfer by Fine-Tuning}
\label{sec: Transfer by Fine-Tuning}

When no weights reach the target, fine-tuning closes the transfer gap by adding new posteriors $q_{M+1},\dots,q_{M'}$ to the pool, each maximizing $\Delta(q)$ for a group $S$ (Algorithm~\ref{alg:column}). We first take $S=\{\tau\}$ and add posteriors until $\widehat V_{\{\tau\}}(R)\le\delta$. By Theorem~\ref{thm:grouplp}, this takes finitely many steps if $V_{\{\tau\}}(R)<\delta$. To see whether $\tau$ can join an existing group, we then take $S=S_i\cup\{\tau\}$ for every $i\in[L']$, where $S_i$ is the group of tasks served by $K_i$. We choose the encoder $K_{i^*}$ for which the worst-task loss is smallest, that is,
\[
i^* = \arg\min_{i \in [L']} \ \widehat V_{S_i\cup\{\tau\}}(R).
\]
If $\widehat V_{S_{i^*}\cup\{\tau\}}(R)\le\delta$, we fine-tune $K_{i^*}$ by solving \eqref{eq:groupLP} with $S=S_{i^*}\cup\{\tau\}$, so that it jointly serves $S_{i^*}$ and $\tau$. Otherwise, we add a dedicated encoder $K_{L'+1}$ by solving \eqref{eq:groupLP} with $S=\{\tau\}$, which achieves the loss $\widehat V_{\{\tau\}}(R)\le\delta$. In either case, all other encoders remain unchanged, and every task has a loss of at most $\delta$.

Fine-tuning is the only step that changes the library, and it is required exactly when $\widehat V_{\{\tau\}}(R)>\delta$. Among the $T$ existing tasks and the first new task, the essential tasks are those defined in Section~\ref{sec: Generalization without Retraining}. We also call each later task essential if it requires fine-tuning, since it changes the library. We now bound how often this happens when new tasks arrive one after another.

\begin{theorem}[Frequency of fine-tuning]
\label{thm:transfer}
Suppose that all tasks are drawn independently from a task distribution $\mathcal{D}$. Let $p_n$ be the probability that the $n$-th new task requires fine-tuning, and $k_n$ be the number of essential tasks among the first $T+n$ tasks. Then $p_{n+1} \le p_n$ for every $n \ge 1$, and for every $1 \le m < n$,
\begin{equation}
\label{eq:frequency}
p_n \le \frac{\mathbb{E}_{\mathcal{D}}[k_n-k_m]}{n-m} \le \frac{\mathbb{E}_{\mathcal{D}}[k_n]}{T+n}.
\end{equation}
Moreover, if $\sup_{\tau} V_{\{\tau\}}(R) < \delta$, then $p_n = o(1/n)$.
\end{theorem}

The proof is in Appendix~\ref{sec: Proof Transfer}, together with the case $\sup_{\tau}V_{\{\tau\}}(R)=\delta$ (Remark~\ref{rem:boundary}). By \eqref{eq:between}, reweighting is never worse than using a deployed encoder directly, so Theorem~\ref{thm:reuse} gives $p_1\le\mathbb{E}_{\mathcal{D}}[k_1]/(T+1)$ for the first new task. The pool only grows, so $\widehat V_{\{\tau\}}(R)$ can only decrease, and later tasks are at most as likely to require fine-tuning. Since $k_n-k_m$ counts the fine-tunings for the new tasks $m+1,\dots,n$, the first bound in \eqref{eq:frequency} shows that a new task requires fine-tuning at most as often as the recent ones did. The second bound extends the guarantee of Theorem~\ref{thm:reuse} to every later task, even after fine-tuning has changed the encoders. It improves with $n$, since $T+n$ grows with every new task, while $k_n$ grows only when fine-tuning is required. If $\sup_{\tau}V_{\{\tau\}}(R)<\delta$, the pool covers almost all tasks drawn from $\mathcal{D}$ over time, so fine-tuning becomes rare and the library stabilizes. This is why no posterior is ever deleted.

\subsection{Serving a Sequence of New Tasks}
\label{sec: Serving a Sequence of New Tasks}

\noindent
\begin{minipage}[t]{0.40\linewidth}
\setlength{\parindent}{1.5em}
\vspace{0pt}
\noindent New tasks arrive one after another, and Algorithm~\ref{alg:extend} serves each of them with the three steps in Figure~\ref{fig: transfer}, from the cheapest to the most expensive. The new posteriors stay in the pool, so what the library learns from one task remains available to all later tasks.

The library does not forget. An encoder is replaced only if its whole group reaches the target, and a reweighted task keeps its weights and posteriors. Every task, existing or new, thus keeps a loss of at most $\delta$, no matter how many tasks arrive later. This avoids catastrophic forgetting, a central problem in continual learning \citep{kirkpatrick2017}.
\end{minipage}\hfill
\begin{minipage}[t]{0.56\linewidth}
\vspace{-1.1em}
\begin{algorithm}[H]
\caption{Serving a new task}\label{alg:extend}
\begin{algorithmic}[1]
\Require $\{(K_i,S_i)\}_{i\in[L']}$, $\{q_m\}_{m\in[M]}$, $P_{Y_\tau|X}$, $R$, $\delta$, $\varepsilon$
\State $i\gets\arg\min_{i\in[L']}\ell_\tau(K_i)$
\If{$\ell_\tau(K_i)\le\delta$} \Comment{reuse}
  \State $S_i\gets S_i\cup\{\tau\}$, \Return $K_i$
\EndIf
\State Solve \eqref{eq:groupLP} for $\{\tau\}$
\If{$\widehat V_{\{\tau\}}(R)\le\delta$} \Comment{reweight}
  \State \Return the encoder of \eqref{eq:groupLP}
\EndIf
\State Enlarge the pool until $\widehat V_{\{\tau\}}(R)\le\delta$ \Comment{fine-tune}
\State Repeat for every $S_i\cup\{\tau\}$ until $\Delta(q) \le \varepsilon$
\State $i^* \gets \arg\min_{i\in[L']} \widehat V_{S_i \cup \{\tau\}}(R)$
\If{$\widehat V_{S_{i^*} \cup \{\tau\}}(R) \le \delta$}
  \State $S_{i^*} \gets S_{i^*} \cup \{\tau\}$
\Else
  \State $i^* \gets L' + 1$, $S_{i^*} \gets \{\tau\}$
\EndIf
\State $K_{i^*}\gets$ encoder of \eqref{eq:groupLP} for $S_{i^*}$, \Return $K_{i^*}$
\end{algorithmic}
\end{algorithm}
\end{minipage}

\medskip
Serving a new task is also cheap. Reuse computes no encoder, and reweighting solves one linear program. Only fine-tuning computes new encoders, at most $L'+1$ of them, and Theorem~\ref{thm:transfer} bounds how often this happens. Rebuilding the library with Algorithm~\ref{alg:library} would instead compute $O(T^2)$ encoders for each new task.

\section{Numerical Experiments}
\label{sec: Numerical Experiments}

We validate our main theorems in Section~\ref{sec: Validating the Theory}, and then apply our algorithms to image and census data, building a library in Section~\ref{sec: Building a Library} and serving new tasks in Section~\ref{sec: Serving New Tasks}. Appendix~\ref{sec: Experimental Details} gives the settings (Table~\ref{tab: settings}) and additional results.

\subsection{Validating the Theory}
\label{sec: Validating the Theory}

We test Theorems~\ref{thm:size}, \ref{thm:reuse}, and~\ref{thm:transfer} on problems where $P_X$ and every $P_{Y_j|X}$ are known, so $L^*(\delta,R)$, the probability that reuse fails, and $p_n$ can be computed and compared with the theoretical bounds.

\begin{figure}[t]
\centering
\includegraphics[width=\linewidth]{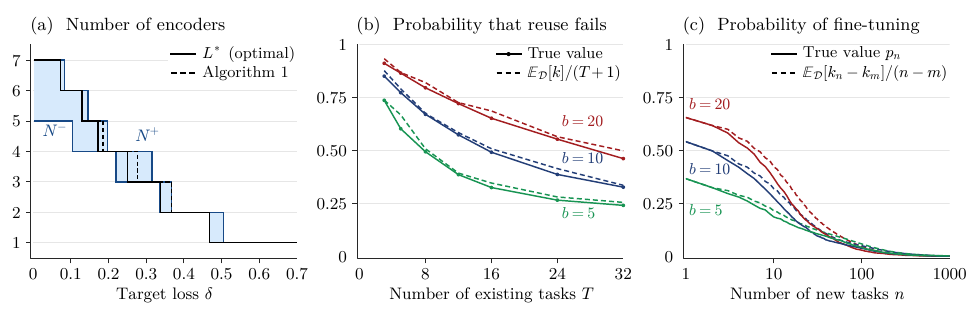}
\caption{The bounds in Theorems~\ref{thm:size}, \ref{thm:reuse}, and~\ref{thm:transfer} against the quantities they bound. Here $R = \log2$. In (b) and (c), $\delta = 0.2$, and each task is a random variation of one of $b$ base tasks. The bound in (c) is the first one in \eqref{eq:frequency} with $m = \lfloor n/2\rfloor$.}
\label{fig: theory}
\end{figure}

\subsubsection*{E1.1: Number of Encoders} Figure~\ref{fig: theory}(a) shows a problem with 10 tasks. For every target $\delta$, $L^*(\delta,R)$ lies between $N^{-}(\delta,R)$ and $N^{+}(\delta,R)$, which differ by at most $2$. Algorithm~\ref{alg:library} uses exactly $L^*(\delta,R)$ encoders for $90\%$ of the targets and one more for the rest. On 300 random problems, it uses exactly $L^*(\delta,R)$ encoders for $95\%$ of the targets, and never more than one extra.

\subsubsection*{E1.2: Probability of Reuse} Each task is now a random variation of one of $b$ base tasks, where $b=5$, $10$, or $20$. The tasks are thus more similar when $b$ is small. Figure~\ref{fig: theory}(b) shows the probability that a new task cannot reuse any deployed encoder. The bound $\mathbb{E}_{\mathcal{D}}[k]/(T+1)$ is tight, exceeding this probability by only $0.02$ on average. Reuse succeeds more often when the library has seen more tasks, and when the tasks are more similar. More similar tasks also give a smaller library.

\subsubsection*{E1.3: Frequency of Fine-Tuning} Starting from a library for $8$ tasks drawn as in E1.2, Algorithm~\ref{alg:extend} serves $1000$ new tasks one after another. In Figure~\ref{fig: theory}(c), $p_n$ never increases, and it is at most $0.0022$ at $n=1000$. The first bound in \eqref{eq:frequency} with $m=\lfloor n/2\rfloor$ is at most $2.1$ times $p_n$ for every $n\ge2$. On average, fewer than $18$ of the $1000$ new tasks require fine-tuning.

\subsection{Building a Library}
\label{sec: Building a Library}

We now build libraries on real data, where the same data naturally have many labels. CUB-200-2011 \citep{wah2011} contains photographs of birds, and its $28$ tasks predict attributes such as wing color. Census \citep{ding2021} contains records of adults, and its $20$ tasks are yes-or-no questions such as whether a person is employed. For photographs, $X$ is the quantized feature of a pretrained network \citep{oquab2024}.

\begin{figure}[t]
\centering
\includegraphics[width=\linewidth]{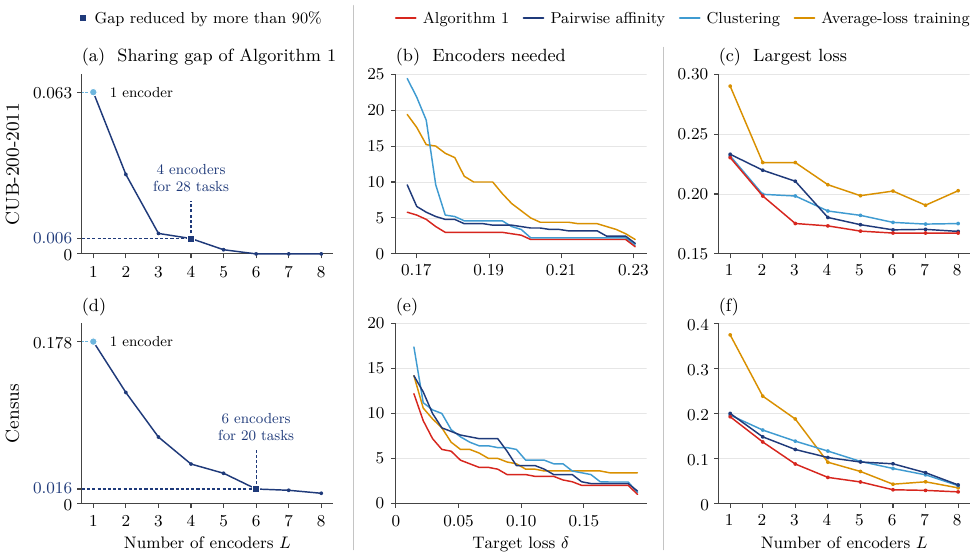}
\caption{Building a library at $R = 2\log2$. (a), (d) Sharing gap of Algorithm~\ref{alg:library}, where $0$ means as good as one encoder per task. (b), (e) Number of encoders needed to reach the target loss $\delta$. (c), (f) Largest loss of a task with $L$ encoders. Coinciding curves are drawn side by side.}
\label{fig: building}
\end{figure}

A few encoders already serve these tasks almost as well as one encoder per task. Figures~\ref{fig: building}(a) and~\ref{fig: building}(d) show the sharing gap of the libraries built by Algorithm~\ref{alg:library}. With $4$ encoders on CUB-200-2011 and $6$ on Census, it is more than $90\%$ smaller than with a single encoder. On Census, compressing $X$ with a single encoder lowers the test accuracy by $7.4$ percentage points on average over the tasks, and with $6$ encoders by $0.6$.

We compare Algorithm~\ref{alg:library} with three existing methods, adapted to our problem. Pairwise affinity \citep{standley2020} computes an encoder for every pair of tasks to decide which tasks belong together. Clustering \citep{ostapenko2024} groups the tasks whose own encoders are similar. Average-loss training minimizes the average loss, the usual objective in multi-task learning \citep{stiles2026}, instead of the largest. All methods use the same budget $R=2\log2$ and the same linear program \eqref{eq:groupLP}, so they differ only in the grouping or the objective.

\subsubsection*{E2.1: Number of Encoders}

Algorithm~\ref{alg:library} needs the fewest encoders at every target (Figures~\ref{fig: building}(b) and~\ref{fig: building}(e)). On average over the targets, it needs $30\%$ fewer encoders than the best existing method on CUB-200-2011, and $26\%$ fewer on Census. It also computes few encoders, $14$ and $31$ on average, while pairwise affinity computes $414$ and $221$.

\subsubsection*{E2.2: Largest Loss}

We now fix the number of encoders $L$. For every $L\le8$, Algorithm~\ref{alg:library} gives the worst task the smallest loss among all methods, on both datasets (Figures~\ref{fig: building}(c) and~\ref{fig: building}(f)) and also on the test data (Table~\ref{tab: test}). With one encoder on Census, average-loss training loses $0.37$ of the $0.42$ nats about whether a person speaks another language at home, while under Algorithm~\ref{alg:library} no task loses more than $0.19$ nats. For $L=2,\dots,8$, our largest loss is $37\%$ lower on Census and $16\%$ lower on CUB-200-2011 than that of average-loss training.

\subsection{Serving New Tasks}
\label{sec: Serving New Tasks}

We now show that a library built for a few tasks also serves tasks that it has never seen. Each task is a yes-or-no question, such as whether the wing of a bird is black. Algorithm~\ref{alg:library} builds a library for $20$ random tasks, with the target $\delta=0.03$ on CUB-200-2011 and $\delta=0.05$ on Census. The remaining tasks, about $130$ and $60$, then arrive one after another in random order. We compare Algorithm~\ref{alg:extend} with two other ways to keep every loss at most $\delta$. \emph{Reuse or add} uses neither reweighting nor fine-tuning, and adds a dedicated encoder whenever a new task cannot reuse a deployed one \citep{aljundi2017}. The other is Algorithm~\ref{alg:extend} without the reweighting step.

\begin{figure}[t]
\centering
\includegraphics[width=\linewidth]{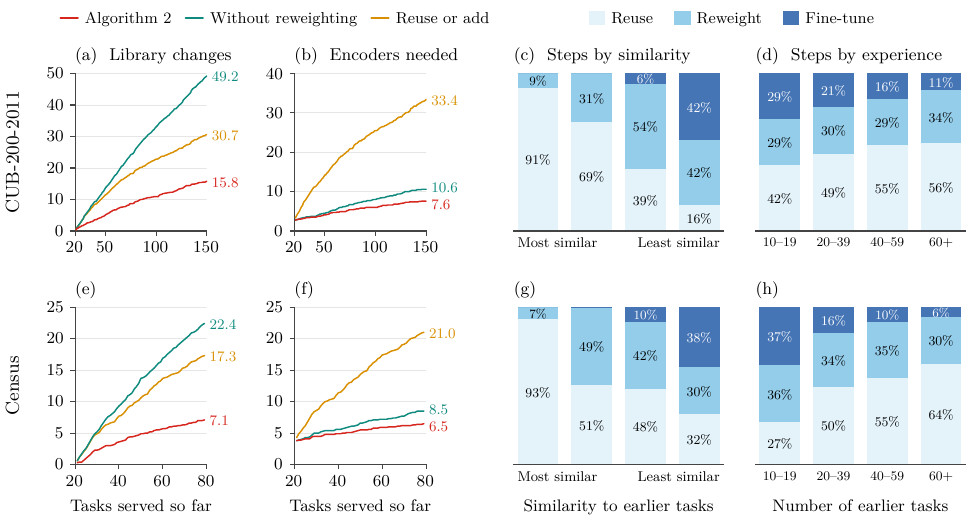}
\caption{Serving new tasks at $R=2\log2$. (a), (e) Number of library changes. (b), (f) Number of encoders in the library. (c), (g) Share of the new tasks that Algorithm~\ref{alg:extend} serves by each step in Figure~\ref{fig: transfer}, in four equal groups by similarity to the earlier tasks. (d), (h) The same shares by the number of earlier tasks, including the runs of E3.3.}
\label{fig: serving}
\end{figure}

\subsubsection*{E3.1: Changes and Size of the Library}

On both datasets, Algorithm~\ref{alg:extend} reaches the target for every new task, and for $88\%$ of them without changing the library (Figures~\ref{fig: serving}(a) and~\ref{fig: serving}(e)). The library changes $1.9$ and $2.4$ times as often with \emph{reuse or add}, and about three times as often without the reweighting step, in line with Theorem~\ref{thm:reweight}. The library also stays small (Figures~\ref{fig: serving}(b) and~\ref{fig: serving}(f)). It holds $7.6$ encoders on average after $150$ tasks on CUB-200-2011, and $6.5$ after $79$ tasks on Census, while \emph{reuse or add} needs $33.4$ and $21.0$. A reweighted task adds no encoder and stores its own weights for the learned posteriors. No earlier task is forgotten, since every loss stays at most $\delta$ as new tasks arrive.

\subsubsection*{E3.2: Share of Each Step}

More than half of the new tasks reuse a deployed encoder, about a third are served by reweighting, and the others require fine-tuning. Which step a new task needs depends on its similarity to the earlier tasks, measured by the smallest sharing cost $\min_j\gamma_{\tau j}$ over the earlier tasks $j$ (Figures~\ref{fig: serving}(c) and~\ref{fig: serving}(g)). In the most similar quarter, more than $90\%$ of the tasks reuse a deployed encoder and none requires fine-tuning. In the least similar quarter, about $40\%$ require fine-tuning. The sharing cost thus indicates, before any encoder is computed, how a new task will be served. On Census, for example, whether a person earns more than $\$100{,}000$ is similar to earlier questions and always reuses a deployed encoder, while whether a person speaks another language at home is not and always requires fine-tuning. Fine-tuning also becomes rarer as more tasks are seen, in line with Theorem~\ref{thm:transfer} (Figures~\ref{fig: serving}(d) and~\ref{fig: serving}(h)). Its share falls from $29\%$ to $11\%$ on CUB-200-2011, and from $37\%$ to $6\%$ on Census.

\section{Related Work}
\label{sec: Related Work}

\textbf{Multi-task and transfer learning.} Multi-task learning trains related tasks jointly, and transfer learning reuses the learned representation for new tasks, which reduces their sample complexity \citep{baxter2000,maurer2016,tripuraneni2020}. Because tasks can interfere when trained jointly, task grouping assigns them to several networks, but relies on training to find the groups \citep{standley2020,fifty2021}. Using only the labels, \citet{tran2019} show that under an encoder trained for task $c$, the log loss of task $j$ exceeds that of task $c$ by at most $H(Y_j\mid Y_c)$. We bound the excess loss instead, which tightens $H(Y_j\mid Y_c)$ to the sharing cost $\gamma_{jc}=H(Y_j\mid Y_c)-H(Y_j\mid X)$, and group all tasks by this cost with a minimax guarantee before any encoder is trained. Minimax multi-task learning \citep{mehta2012} also minimizes the worst-case loss, but with a single representation and a guarantee for new tasks that depends on the complexity of the hypothesis space. We use $L$ encoders, and our guarantee in Theorem~\ref{thm:reuse} depends on the number of essential tasks instead.

\textbf{Information bottleneck.} This work is highly inspired by the classical information bottleneck \citep{tishby1999}, which is the special case $T = 1$ of our model. Existing variants measure compression by the entropy $H(U)$ \citep{strouse2016}, replace the mutual information by other measures \citep{asoodeh2020,tang2026}, parameterize the encoder by a neural network \citep{alemi2017}, or let several encoders each observe a different source \citep{aguerri2021}. Our problem is a variant for multiple tasks. While \citet{stiles2026} minimize a weighted average of the task losses with a single encoder, each of our encoders minimizes the largest loss in its group of tasks, as in \eqref{eq:group}. Instead of computing the encoder with a generalized Blahut--Arimoto algorithm \citep{blahut1972,arimoto1972,tishby1999}, we solve a linear program over a pool of posteriors, and Theorem~\ref{thm:grouplp} bounds the gap to the best encoder overall.

\textbf{K-adaptability and universal representations.} In robust optimization, K-adaptability prepares several policies in advance and implements the best one once the uncertainty is revealed \citep{bertsimas2010,hanasusanto2015}. This idea motivates our work and the min-max-min form of \eqref{eq:val}, where the policies are encoders and the uncertainty is the task. While \citet{kurtz2026} bounds the number of policies that suffice for an optimal solution, Theorem~\ref{thm:size} bounds the number of encoders from both sides for every target loss $\delta\ge V^{(T)}(R)$. Universal representations are likewise prepared before the task is known, and existing work differs in how it measures their performance over the tasks. Universal features \citep{huang2024,yuan2026} optimize the average performance. Other work considers the worst case, by compressing data for all tasks invariant under given transformations \citep{dubois2021} or by minimizing the largest regret over a class of prediction tasks \citep{uzan2024}. We also consider the worst case, but choose among $L$ encoders once the task is revealed, so every task can be served well even when no single encoder suffices.

\textbf{Model libraries and continual learning.} Model libraries serve new tasks with modules learned from earlier ones \citep{ostapenko2024}, for example by searching for their combination weights \citep{huang2023}. Our reweighting instead finds the optimal weights by a linear program, and can serve exponentially more tasks than the encoders alone (Theorem~\ref{thm:reweight}). Continual learning serves tasks that arrive one after another without forgetting the earlier ones, by protecting important network weights \citep{kirkpatrick2017} or by adding and expanding networks \citep{aljundi2017,rusu2016,yoon2018}. Our fine-tuning changes or adds one encoder, and keeps every earlier task at a loss of at most $\delta$. Theorem~\ref{thm:transfer} bounds how often it is needed.

\section{Conclusion}
\label{sec: Conclusion}

We studied how a small library of encoders can serve every task well under a limited information budget, by minimizing the loss of the worst-served task. The library can be planned before any encoder is trained. The sharing cost $\gamma_{jc}$ groups the tasks and bounds the loss added by sharing, and we give lower and upper bounds on the number of encoders needed. Each encoder is computed by linear programming with a provably vanishing optimality gap. The library can also serve new tasks with little change. The similarity among tasks that keeps the library small can help it generalize, and a new task can reuse a deployed encoder with a guaranteed probability. When reuse fails, reweighting what the library has learned can serve exponentially more tasks than the encoders alone. Under a mild condition, the probability of fine-tuning vanishes as new i.i.d.\ tasks arrive, and the library stabilizes. Every task, existing or new, stays within the target loss. On image and census data, our method reaches every target loss with the fewest encoders, and serves most of the new tasks without changing the library. We believe our results provide a theoretical foundation for the design and reuse of universal representations under information constraints, and are of broader value to machine learning and statistical inference.

\bibliographystyle{plainnat}
\bibliography{references}

@inproceedings{standley2020,
  title     = {Which Tasks Should Be Learned Together in Multi-task Learning?},
  author    = {Standley, Trevor and Zamir, Amir and Chen, Dawn and Guibas, Leonidas and Malik, Jitendra and Savarese, Silvio},
  booktitle = {Proceedings of the 37th International Conference on Machine Learning},
  series    = {Proceedings of Machine Learning Research},
  volume    = {119},
  pages     = {9120--9132},
  year      = {2020}
}

@inproceedings{fifty2021,
  title     = {Efficiently Identifying Task Groupings for Multi-Task Learning},
  author    = {Fifty, Chris and Amid, Ehsan and Zhao, Zhe and Yu, Tianhe and Anil, Rohan and Finn, Chelsea},
  booktitle = {Advances in Neural Information Processing Systems},
  volume    = {34},
  year      = {2021}
}

@inproceedings{ostapenko2024,
  title     = {Towards Modular {LLM}s by Building and Reusing a Library of {L}o{RA}s},
  author    = {Ostapenko, Oleksiy and Su, Zhan and Ponti, Edoardo and Charlin, Laurent and Le Roux, Nicolas and Caccia, Lucas and Sordoni, Alessandro},
  booktitle = {Proceedings of the 41st International Conference on Machine Learning},
  series    = {Proceedings of Machine Learning Research},
  volume    = {235},
  pages     = {38885--38904},
  year      = {2024}
}

@inproceedings{aljundi2017,
  title     = {Expert Gate: Lifelong Learning with a Network of Experts},
  author    = {Aljundi, Rahaf and Chakravarty, Punarjay and Tuytelaars, Tinne},
  booktitle = {Proceedings of the IEEE Conference on Computer Vision and Pattern Recognition},
  pages     = {3366--3375},
  year      = {2017}
}

@inproceedings{huang2023,
  title     = {{LoraHub}: Efficient Cross-Task Generalization via Dynamic {LoRA} Composition},
  author    = {Huang, Chengsong and Liu, Qian and Lin, Bill Yuchen and Pang, Tianyu and Du, Chao and Lin, Min},
  booktitle = {Conference on Language Modeling},
  year      = {2024}
}

@inproceedings{mehta2012,
  title     = {Minimax Multi-Task Learning and a Generalized Loss-Compositional Paradigm for {MTL}},
  author    = {Mehta, Nishant A. and Lee, Dongryeol and Gray, Alexander G.},
  booktitle = {Advances in Neural Information Processing Systems},
  volume    = {25},
  pages     = {2150--2158},
  year      = {2012}
}

@inproceedings{tran2019,
  title     = {Transferability and Hardness of Supervised Classification Tasks},
  author    = {Tran, Anh T. and Nguyen, Cuong V. and Hassner, Tal},
  booktitle = {Proceedings of the IEEE/CVF International Conference on Computer Vision},
  pages     = {1395--1405},
  year      = {2019}
}

@article{baxter2000,
  title   = {A Model of Inductive Bias Learning},
  author  = {Baxter, Jonathan},
  journal = {Journal of Artificial Intelligence Research},
  volume  = {12},
  pages   = {149--198},
  year    = {2000}
}

@article{bertsimas2010,
  title   = {Finite Adaptability in Multistage Linear Optimization},
  author  = {Bertsimas, Dimitris and Caramanis, Constantine},
  journal = {IEEE Transactions on Automatic Control},
  volume  = {55},
  number  = {12},
  pages   = {2751--2766},
  year    = {2010},
  doi     = {10.1109/TAC.2010.2049764}
}

@article{hanasusanto2015,
  title   = {{K}-Adaptability in Two-Stage Robust Binary Programming},
  author  = {Hanasusanto, Grani A. and Kuhn, Daniel and Wiesemann, Wolfram},
  journal = {Operations Research},
  volume  = {63},
  number  = {4},
  pages   = {877--891},
  year    = {2015},
  doi     = {10.1287/opre.2015.1392}
}

@article{kurtz2026,
  title   = {Bounding the Optimal Number of Policies for Robust {K}-Adaptability},
  author  = {Kurtz, Jannis},
  journal = {Mathematical Programming},
  year    = {2026},
  doi     = {10.1007/s10107-026-02329-1}
}

@inproceedings{uzan2024,
  title     = {A Representation-Learning Game for Classes of Prediction Tasks},
  author    = {Uzan, Neria and Weinberger, Nir},
  booktitle = {International Conference on Learning Representations},
  year      = {2024}
}

@inproceedings{tishby1999,
  title     = {The Information Bottleneck Method},
  author    = {Tishby, Naftali and Pereira, Fernando C. and Bialek, William},
  booktitle = {Proceedings of the 37th Annual Allerton Conference on Communication, Control, and Computing},
  pages     = {368--377},
  year      = {1999}
}

@article{stiles2026,
  title   = {Optimal Multitask Representations Under a Rate Constraint: An Information Bottleneck Analysis},
  author  = {Stiles, Nicholas and Wornell, Gregory W.},
  journal = {arXiv preprint arXiv:2610.30493},
  year    = {2026}
}

@techreport{wah2011,
  title       = {The {Caltech-UCSD} {Birds-200-2011} Dataset},
  author      = {Wah, Catherine and Branson, Steve and Welinder, Peter and Perona, Pietro and Belongie, Serge},
  institution = {California Institute of Technology},
  number      = {CNS-TR-2011-001},
  year        = {2011}
}

@article{oquab2024,
  title   = {{DINOv2}: Learning Robust Visual Features without Supervision},
  author  = {Oquab, Maxime and Darcet, Timoth{\'e}e and Moutakanni, Th{\'e}o and Vo, Huy and Szafraniec, Marc and Khalidov, Vasil and Fernandez, Pierre and Haziza, Daniel and Massa, Francisco and El-Nouby, Alaaeldin and Assran, Mahmoud and Ballas, Nicolas and Galuba, Wojciech and Howes, Russell and Huang, Po-Yao and Li, Shang-Wen and Misra, Ishan and Rabbat, Michael and Sharma, Vasu and Synnaeve, Gabriel and Xu, Hu and J{\'e}gou, Herv{\'e} and Mairal, Julien and Labatut, Patrick and Joulin, Armand and Bojanowski, Piotr},
  journal = {Transactions on Machine Learning Research},
  year    = {2024}
}

@article{bengio2013,
  title   = {Representation Learning: A Review and New Perspectives},
  author  = {Bengio, Yoshua and Courville, Aaron and Vincent, Pascal},
  journal = {IEEE Transactions on Pattern Analysis and Machine Intelligence},
  volume  = {35},
  number  = {8},
  pages   = {1798--1828},
  year    = {2013},
  doi     = {10.1109/TPAMI.2013.50}
}

@inproceedings{dubois2021,
  title     = {Lossy Compression for Lossless Prediction},
  author    = {Dubois, Yann and Bloem-Reddy, Benjamin and Ullrich, Karen and Maddison, Chris J.},
  booktitle = {Advances in Neural Information Processing Systems},
  volume    = {34},
  year      = {2021}
}

@article{gonzalez1985,
  title   = {Clustering to Minimize the Maximum Intercluster Distance},
  author  = {Gonzalez, Teofilo F.},
  journal = {Theoretical Computer Science},
  volume  = {38},
  pages   = {293--306},
  year    = {1985}
}

@article{lubbecke2005,
  title   = {Selected Topics in Column Generation},
  author  = {L{\"u}bbecke, Marco E. and Desrosiers, Jacques},
  journal = {Operations Research},
  volume  = {53},
  number  = {6},
  pages   = {1007--1023},
  year    = {2005}
}

@article{kirkpatrick2017,
  title   = {Overcoming Catastrophic Forgetting in Neural Networks},
  author  = {Kirkpatrick, James and Pascanu, Razvan and Rabinowitz, Neil and Veness, Joel and Desjardins, Guillaume and Rusu, Andrei A. and Milan, Kieran and Quan, John and Ramalho, Tiago and Grabska-Barwinska, Agnieszka and Hassabis, Demis and Clopath, Claudia and Kumaran, Dharshan and Hadsell, Raia},
  journal = {Proceedings of the National Academy of Sciences},
  volume  = {114},
  number  = {13},
  pages   = {3521--3526},
  year    = {2017}
}

@article{rusu2016,
  title   = {Progressive Neural Networks},
  author  = {Rusu, Andrei A. and Rabinowitz, Neil C. and Desjardins, Guillaume and Soyer, Hubert and Kirkpatrick, James and Kavukcuoglu, Koray and Pascanu, Razvan and Hadsell, Raia},
  journal = {arXiv preprint arXiv:1606.04671},
  year    = {2016}
}

@inproceedings{yoon2018,
  title     = {Lifelong Learning with Dynamically Expandable Networks},
  author    = {Yoon, Jaehong and Yang, Eunho and Lee, Jeongtae and Hwang, Sung Ju},
  booktitle = {International Conference on Learning Representations},
  year      = {2018}
}

@article{cortes1995,
  title   = {Support-Vector Networks},
  author  = {Cortes, Corinna and Vapnik, Vladimir},
  journal = {Machine Learning},
  volume  = {20},
  number  = {3},
  pages   = {273--297},
  year    = {1995}
}

@book{vapnik1995,
  title     = {The Nature of Statistical Learning Theory},
  author    = {Vapnik, Vladimir N.},
  publisher = {Springer},
  year      = {1995}
}

@article{bousquet2002,
  title   = {Stability and Generalization},
  author  = {Bousquet, Olivier and Elisseeff, Andr{\'e}},
  journal = {Journal of Machine Learning Research},
  volume  = {2},
  pages   = {499--526},
  year    = {2002}
}

@inproceedings{ding2021,
  title={Retiring {Adult}: New Datasets for Fair Machine Learning},
  author={Ding, Frances and Hardt, Moritz and Miller, John and Schmidt, Ludwig},
  booktitle={Advances in Neural Information Processing Systems},
  volume={34},
  year={2021}
}

@article{maurer2016,
  author  = {Maurer, Andreas and Pontil, Massimiliano and Romera-Paredes, Bernardino},
  title   = {The Benefit of Multitask Representation Learning},
  journal = {Journal of Machine Learning Research},
  volume  = {17},
  number  = {81},
  pages   = {1--32},
  year    = {2016}
}

@inproceedings{tripuraneni2020,
  author    = {Tripuraneni, Nilesh and Jordan, Michael I. and Jin, Chi},
  title     = {On the Theory of Transfer Learning: The Importance of Task Diversity},
  booktitle = {Advances in Neural Information Processing Systems},
  volume    = {33},
  year      = {2020}
}

@article{huang2024,
  title   = {Universal Features for High-Dimensional Learning and Inference},
  author  = {Huang, Shao-Lun and Makur, Anuran and Wornell, Gregory W. and Zheng, Lizhong},
  journal = {Foundations and Trends in Communications and Information Theory},
  volume  = {21},
  number  = {1--2},
  pages   = {1--299},
  year    = {2024},
  doi     = {10.1561/0100000107}
}

@article{yuan2026,
  title   = {Universal Distributed Feature Extraction Complementary to Side Information via {H}-Score},
  author  = {Xinjie, Yuan and Tang, Dier and Huang, Shao-Lun},
  journal = {arXiv preprint arXiv:2610.16707},
  year    = {2026},
  note    = {To appear in IEEE Information Theory Workshop (ITW), 2027}
}

@article{tang2026,
  title   = {Mutual Information Constrained {Chernoff} Bottleneck},
  author  = {Tang, Dier and Han, Guangyue},
  journal = {arXiv preprint arXiv:2609.37994},
  year    = {2026},
  note    = {Short version to appear in IEEE Information Theory Workshop (ITW), 2027}
}

@article{blahut1972,
  title   = {Computation of Channel Capacity and Rate-Distortion Functions},
  author  = {Blahut, Richard E.},
  journal = {IEEE Transactions on Information Theory},
  volume  = {18},
  number  = {4},
  pages   = {460--473},
  year    = {1972},
  doi     = {10.1109/TIT.1972.1054855}
}

@article{arimoto1972,
  title   = {An Algorithm for Computing the Capacity of Arbitrary Discrete Memoryless Channels},
  author  = {Arimoto, Suguru},
  journal = {IEEE Transactions on Information Theory},
  volume  = {18},
  number  = {1},
  pages   = {14--20},
  year    = {1972},
  doi     = {10.1109/TIT.1972.1054753}
}

@inproceedings{alemi2017,
  title     = {Deep Variational Information Bottleneck},
  author    = {Alemi, Alexander A. and Fischer, Ian and Dillon, Joshua V. and Murphy, Kevin},
  booktitle = {International Conference on Learning Representations},
  year      = {2017}
}

@article{aguerri2021,
  title   = {Distributed Variational Representation Learning},
  author  = {Aguerri, I{\~n}aki Estella and Zaidi, Abdellatif},
  journal = {IEEE Transactions on Pattern Analysis and Machine Intelligence},
  volume  = {43},
  number  = {1},
  pages   = {120--138},
  year    = {2021},
  doi     = {10.1109/TPAMI.2019.2928806}
}

@inproceedings{strouse2016,
  title     = {The Deterministic Information Bottleneck},
  author    = {Strouse, DJ and Schwab, David J.},
  booktitle = {Proceedings of the 32nd Conference on Uncertainty in Artificial Intelligence},
  year      = {2016}
}

@article{asoodeh2020,
  title   = {Bottleneck Problems: An Information and Estimation-Theoretic View},
  author  = {Asoodeh, Shahab and Calmon, Flavio P.},
  journal = {Entropy},
  volume  = {22},
  number  = {11},
  pages   = {1325},
  year    = {2020},
  doi     = {10.3390/e22111325}
}

@book{elgamal2011,
  title={Network Information Theory},
  author={El Gamal, Abbas and Kim, Young-Han},
  publisher={Cambridge University Press},
  year={2011}
}

@inproceedings{alhejji2020,
  title={A Tight Uniform Continuity Bound for Equivocation},
  author={Alhejji, Mohammad A. and Smith, Graeme},
  booktitle={IEEE International Symposium on Information Theory},
  pages={2270--2274},
  year={2020}
}

@article{wyner1973,
  author  = {Wyner, Aaron D. and Ziv, Jacob},
  title   = {A theorem on the entropy of certain binary sequences and applications--{I}},
  journal = {IEEE Transactions on Information Theory},
  volume  = {19},
  number  = {6},
  pages   = {769--772},
  year    = {1973}
}

@article{whytock2023,
  title={Real-time alerts from {AI}-enabled camera traps using the {Iridium} satellite network: A case-study in {Gabon}, {Central Africa}},
  author={Whytock, Robin C. and Suijten, Thijs and van Deursen, Tim and {\'S}wie{\.z}ewski, J{\k{e}}drzej and Mermiaghe, Herv{\'e} and Madamba, Nazaire and Mouckoumou, Narcisse and Zwerts, Joeri A. and Koumba Pambo, Aur{\'e}lie Flore and {Bahaa-el-din}, Laila and Brittain, Stephanie and Cardoso, Anabelle W. and Henschel, Philipp and Lehmann, David and Momboua, Brice Roxan and Makaga, Lo{\"i}c and Orbell, Christopher and White, Lee J. T. and Iponga, Donald Midoko and Abernethy, Katharine A.},
  journal={Methods in Ecology and Evolution},
  volume={14},
  number={3},
  pages={867--874},
  year={2023}
}

@article{norouzzadeh2018,
  title={Automatically identifying, counting, and describing wild animals in camera-trap images with deep learning},
  author={Norouzzadeh, Mohammad Sadegh and Nguyen, Anh and Kosmala, Margaret and Swanson, Alexandra and Palmer, Meredith S. and Packer, Craig and Clune, Jeff},
  journal={Proceedings of the National Academy of Sciences},
  volume={115},
  number={25},
  pages={E5716--E5725},
  year={2018}
}

\newpage
\appendix

\section{Notation}
\label{sec: Notation}

Table~\ref{tab:notation} lists the main symbols. The indices $i$, $j$, $c$, and $m$ stand for encoders, tasks, centers, and encoder outputs, respectively.

\begin{table}[h!]
\centering
\caption{Main symbols.}
\label{tab:notation}
\smallskip
\begin{tabular}{@{}l@{\hspace{1.5em}}l@{\hspace{1.5em}}l@{}}
\toprule
Symbol & Meaning & Defined in \\
\midrule
\multicolumn{3}{@{}l}{\textit{Tasks and encoders}} \\
$X$, $P_X$, $\mathcal{X}$ & data, its distribution, and its finite alphabet & Section~\ref{sec: Problem Setup} \\
$T$, $[T]$ & number of existing tasks, and the set $\{1,\dots,T\}$ & Section~\ref{sec: Problem Setup} \\
$Y_j$, $P_{Y_j|X}$ & label of task $j$, and the conditional probability specifying it & Section~\ref{sec: Problem Setup} \\
$K=P_{U|X}$, $U$ & encoder and its output & Section~\ref{sec: Problem Setup} \\
$R$, $\mathcal{K}_R$ & information budget, and the set of feasible encoders & \eqref{eq:feasible} \\
$\ell_j(K)$ & excess loss of task $j$ under the encoder $K$ & \eqref{eq:loss} \\
\addlinespace
\multicolumn{3}{@{}l}{\textit{Building the library}} \\
$V^{(L)}(R)$ & minimax value of $L$ encoders & \eqref{eq:val} \\
$V^{(L)}(R)-V^{(T)}(R)$ & sharing gap & Section~\ref{sec: Problem Setup} \\
$V_S(R)$ & worst-task loss of the best encoder for the group $S$ & \eqref{eq:group} \\
$\gamma_{jc}$ & sharing cost of serving task $j$ with an encoder for task $c$ & \eqref{eq:gamma} \\
$\rho^*_L$ & largest cost from a task to its center, for the best $L$ centers & \eqref{eq:radius} \\
$\delta$ & target loss of every task & Section~\ref{sec: Grouping the Tasks} \\
$L^*(\delta,R)$ & smallest number of encoders that reaches $\delta$ & \eqref{eq:size} \\
$N^{-}(\delta,R)$, $N^{+}(\delta,R)$ & lower and upper bounds on $L^*(\delta,R)$ & \eqref{eq:Nlower} \\
$K^A_R$ & encoder that outputs sampled labels of the tasks in $A$ & Section~\ref{sec: Grouping the Tasks} \\
$q_m=P_{X|U=m}$ & posterior of $X$ at the encoder output $m$ & Section~\ref{sec: Computing the Encoder of a Group} \\
$\widehat V_S(R)$ & value of $V_S(R)$ when the posteriors come from a fixed pool & \eqref{eq:groupLP} \\
$\widehat V_S(R)-V_S(R)$ & optimality gap & Section~\ref{sec: Computing the Encoder of a Group} \\
$\Delta(q)$ & violation of the dual constraint by the posterior $q$ & \eqref{eq:reduced} \\
$\lambda_j$, $\mu$, $\nu$ & optimal dual variables, which define $\Delta(q)$ & \eqref{eq:dual} \\
$L'$ & number of encoders in the library of Algorithm~\ref{alg:library} & \eqref{eq:algorithm} \\
\addlinespace
\multicolumn{3}{@{}l}{\textit{Serving new tasks}} \\
$Y_\tau$ & label of the new task & Section~\ref{sec: Generalization and Transfer to New Tasks} \\
$\widehat V_{\{\tau\}}(R)-V_{\{\tau\}}(R)$ & transfer gap & \eqref{eq:transfergap} \\
$S_i$ & group of tasks that use the encoder $K_i$ & Section~\ref{sec: Transfer by Fine-Tuning} \\
$\mathcal{D}$ & task distribution & Theorem~\ref{thm:reuse} \\
$k$ & number of essential tasks among $\tau$ and the $T$ existing tasks & Theorem~\ref{thm:reuse} \\
$p_n$ & probability that the $n$-th new task requires fine-tuning & Theorem~\ref{thm:transfer} \\
$k_n$ & number of essential tasks among the first $T+n$ tasks & Theorem~\ref{thm:transfer} \\
\bottomrule
\end{tabular}
\end{table}

\section{Proofs}
\label{sec: Proofs}

\subsection{Preliminaries}
\label{sec: Preliminaries}

We use three lemmas. Lemma~\ref{lem:exist} is standard and shows that an optimal encoder exists. Lemma~\ref{lem:continuity} shows that similar posteriors carry similar information about every label. Lemma~\ref{lem:finite} shows that only finitely many posteriors with a large violation $\Delta(q)$ can be added to the pool. This gives the convergence in Theorem~\ref{thm:grouplp} and $p_n = o(1/n)$ in Theorem~\ref{thm:transfer}.

\begin{lemma}[Attainability]
\label{lem:exist}
For every nonempty group $S$ and every budget $R>0$, the minimum in \eqref{eq:group} is attained. Hence the minimum in \eqref{eq:val} is also attained.
\end{lemma}

By the support lemma \citep[Appendix~C]{elgamal2011}, it suffices to consider encoders with at most $|\mathcal{X}|+|S|$ outputs. The encoders in $\mathcal{K}_R$ with this many outputs form a nonempty compact set \citep[Lemma~4.1]{tang2026}, so the minimum is attained.

\begin{lemma}[Continuity of mutual information]
\label{lem:continuity}
For $q,r\in\mathcal{P}(\mathcal{X})$, let $t=\frac12\sum_{x\in\mathcal{X}}|q(x)-r(x)|$ be their total variation distance. For every label $Y$ with conditional probability $P_{Y|X}$,
\begin{equation}
\label{eq:continuity}
|I_q(X;Y)-I_r(X;Y)|\le 2\big(h(t)+t\log|\mathcal{X}|\big),
\end{equation}
where $h(t)=-t\log t-(1-t)\log(1-t)$ is the binary entropy function. The right-hand side does not depend on the label, and it tends to zero as $t\to0$.
\end{lemma}

Let $H_q(X)$ and $H_q(X \mid Y)$ be the entropies when $X \sim q$, so that $I_q(X;Y) = H_q(X) - H_q(X \mid Y)$. Since $P_{Y|X}$ is the same for $q$ and $r$, the two joint distributions of $(X,Y)$ also have total variation distance
\[
\frac12 \sum_{x,y} \big|q(x) \, P_{Y|X} (y \mid x) - r(x) \, P_{Y|X}(y \mid x) \big| = \frac12 \sum_{x \in \mathcal{X}} |q(x) - r(x)| = t.
\]
By \citet{alhejji2020}, $|H_q(X\mid Y) - H_r(X \mid Y)| \le h(t) + t \log|\mathcal{X}|$ for every label $Y$. Taking $Y$ constant gives the same bound for $|H_q(X) - H_r(X)|$. Adding the two bounds gives \eqref{eq:continuity}.

\begin{lemma}[Finitely many new posteriors]
\label{lem:finite}
Let the pool contain $P_X$ and all point masses on $\mathcal{X}$, and add posteriors to it one after another. For every $\varepsilon>0$, at most $N_\varepsilon$ of them satisfy $\Delta(q)\ge\varepsilon$ when they are added, where $N_\varepsilon$ depends only on $P_X$, $R$, and $\varepsilon$. The group $S$ in \eqref{eq:groupLP} may differ from one addition to the next.
\end{lemma}

\begin{proof}
Every posterior $q_m$ in the pool satisfies $\Delta(q_m)\le0$, since this is its constraint in \eqref{eq:dual}. The function $\Delta$ is different each time \eqref{eq:groupLP} is solved, but it always varies slowly in $q$. We show below that there is a $t_\varepsilon>0$, depending only on $P_X$, $R$, and $\varepsilon$, such that each of these functions satisfies $|\Delta(q)-\Delta(r)|<\varepsilon$ whenever the total variation distance between $q$ and $r$ is less than $t_\varepsilon$. A posterior added with $\Delta(q)\ge\varepsilon$ is then at distance at least $t_\varepsilon$ from every posterior already in the pool. Since $\mathcal{P}(\mathcal{X})$ is compact, at most a finite number $N_\varepsilon$ of posteriors can be this far from each other.

To find $t_\varepsilon$, we expand $D_{\mathrm{KL}}(q\,\|\,P_X)$ in \eqref{eq:reduced}. This gives
\[
\Delta(q)=\mu\,H_q(X)-\sum_{x\in\mathcal{X}}s(x)\,q(x)-\sum_{j\in S}\lambda_j\,I_q(X;Y_j),
\qquad s(x)=\mu\log\frac{1}{P_X(x)}-\nu(x).
\]
By strong duality, $\sum_{x}\nu(x)P_X(x)-\mu R=\widehat V_S(R)\ge0$. The constraint for the posterior $P_X$ gives $\sum_{x}\nu(x)P_X(x)\le\sum_{j\in S}\lambda_j I(X;Y_j)\le H(X)$. Hence $0\le\mu\le H(X)/R$. The constraint for the point mass on $x$ gives $s(x)\ge0$, and the average of $s$ satisfies
\[
\sum_{x\in\mathcal{X}}P_X(x)\,s(x)=\mu H(X)-\sum_{x\in\mathcal{X}}\nu(x)\,P_X(x)\le\frac{H(X)^2}{R}.
\]
Thus $\mu$ and every $s(x)$ are bounded by constants that depend only on $P_X$ and $R$, and $\sum_{j\in S}\lambda_j=1$. When $q$ is replaced by $r$ at total variation distance $t$, the sum over $x$ changes by at most $t\max_{x}s(x)$. By Lemma~\ref{lem:continuity}, $H_q(X)=I_q(X;X)$ and every $I_q(X;Y_j)$ also change by an amount that tends to zero as $t\to0$, whatever the labels are. Hence such a $t_\varepsilon$ exists.
\end{proof}

\subsection{Proof of Theorem~\ref{prop:group}}
\label{sec: Proof Grouping}

\begin{proof}
Since $V_S(R)\ge V_{\{j\}}(R)$ for every $j\in S$, \eqref{eq:partition} gives
\begin{equation}
\label{eq:V^T(R)=max}
    V^{(T)}(R) = \max_{j \in [T]}V_{\{j\}}(R).
\end{equation}
Let $C$ attain the minimum in \eqref{eq:radius}, and let $K_c\in\mathcal{K}_R$ attain $V_{\{c\}}(R)$ for each $c\in C$, with the attainability guaranteed by Lemma~\ref{lem:exist}. For a task $j$ with nearest center $c\in C$, \eqref{eq:radius} gives
\[
\gamma_{jc} = \min_{c' \in C} \ \gamma_{jc'} \le \max_{j' \in [T]} \ \min_{c' \in C} \ \gamma_{j'c'} = \rho^*_L.
\]
Combining this with \eqref{eq:share} and \eqref{eq:V^T(R)=max}, we have
\[
\ell_j(K_c) \le \ell_c(K_c) + \gamma_{jc} \le V_{\{c\}}(R) + \rho^*_L \le V^{(T)}(R) + \rho^*_L.
\]
The library $\{K_c\}_{c\in C}$ has at most $L$ encoders, so $V^{(L)}(R) \le V^{(T)}(R) + \rho^*_L$. Then, together with $V^{(L)}(R)\ge V^{(T)}(R)$, we derive
\[
0 \leq V^{(L)}(R) - V^{(T)}(R) \leq \rho^*_L. \qedhere
\]
\end{proof}

\subsection{Proof of Theorem~\ref{thm:size} and a Stronger Result}
\label{sec: Proof Size}

We prove a stronger result, Theorem~\ref{thm:sharper}, from which Theorem~\ref{thm:size} follows. By \eqref{eq:partition}, we have
\begin{equation}
\label{eq:Lpartition}
L^*(\delta,R) = \min_{\pi \in \Pi_T}\Big\{|\pi|: \ \max_{S \in \pi} \ V_S(R) \le \delta \Big\},
\end{equation}
where $\Pi_T$ is the set of all partitions of $[T]$. Checking $V_S(R) \le \delta$ requires computing an encoder. We therefore use two conditions that can be checked without one. A necessary condition gives a lower bound on $L^*(\delta, R)$, and a sufficient condition gives an upper bound.

We start with the necessary condition. If one encoder keeps every loss in $S$ at most $\delta$, its budget must cover what every subset of $S$ needs,
\begin{equation}
\label{eq:necessary}
I(X;Y_A)-|A|\,\delta\le R\qquad\text{for every } A\subseteq S.
\end{equation}
Replacing $V_S(R)\le\delta$ in \eqref{eq:Lpartition} by this condition, we define
\begin{equation}
\label{eq:Nunder}
\underline N(\delta,R)=\min_{\pi\in\Pi_T}\Big\{|\pi|:\ \max_{S\in\pi}\ \max_{A\subseteq S}\ \big(I(X;Y_A)-|A|\,\delta\big)\le R\Big\}.
\end{equation}

For the sufficient condition, let the encoder $K_w$ draw a task subset $A$ with probability $w(A)$, independently of $X$, and output $A$ together with labels $\widetilde Y_A$ sampled from $P_{Y_A|X}$. The encoder $K^A_R$ in Section~\ref{sec: Grouping the Tasks} is the special case that draws either $A$ or the empty set. The encoder $K_w$ serves every task in $S$ within the budget if
\begin{equation}
\label{eq:sufficient}
\begin{aligned}
I_{K_w}(U;X)&=\sum_{A\subseteq[T]}w(A)\,I(X;Y_A)\le R,\\
\ell_j(K_w)&=\sum_{A\subseteq[T]}w(A)\,I(X;Y_j\mid\widetilde Y_A)\le\delta\quad\text{for every } j\in S.
\end{aligned}
\end{equation}
For any collection $\mathcal{W}$ of distributions $w$ with $K_w\in\mathcal{K}_R$, the tasks that miss the target $\delta$ under every encoder $K_w$ with $w\in\mathcal{W}$ form the set
\[
B_{\mathcal{W}}(\delta, R) = \big\{j \in [T]: \ \min_{w \in \mathcal{W}} \, \ell_j(K_w) > \delta \big\}.
\]
Replacing the encoders $K^A_R$ in \eqref{eq:Nlower} by the encoders $K_w$, we define
\begin{equation}
\label{eq:Nover}
\overline N(\delta,R)=\min_{|\mathcal{W}|\le T}\big\{|\mathcal{W}|+|B_{\mathcal{W}}(\delta,R)|\big\}.
\end{equation}
Together with $N^{-}(\delta,R)$ and $N^{+}(\delta,R)$ in \eqref{eq:Nlower}, we obtain the following stronger theorem.

\begin{theorem}[Sharper bounds on the number of encoders]
\label{thm:sharper}
For every budget $R>0$ and every target $\delta\ge V^{(T)}(R)$,
\begin{equation}
\label{eq:sharper}
N^{-}(\delta,R)\ \overset{\mathrm{(a)}}{\le}\ \underline N(\delta,R)\ \overset{\mathrm{(b)}}{\le}\ L^*(\delta,R)\ \overset{\mathrm{(c)}}{\le}\ \overline N(\delta,R)\ \overset{\mathrm{(d)}}{\le}\ N^{+}(\delta,R)\ \overset{\mathrm{(e)}}{\le}\ T.
\end{equation}
If the labels $Y_1,\dots,Y_T$ are independent functions of $X$, then $\underline N(\delta,R)=L^*(\delta,R)=\overline N(\delta,R)$.
\end{theorem}

\begin{proof}
\textbf{(a)} Let the partition $\{S_1,\dots,S_n\}$ attain the minimum in \eqref{eq:Nunder}, where $n=\underline N(\delta,R)$. Since the labels are conditionally independent given $X$, for every $A\subseteq[T]$,
\[
I(X;Y_A)\le\sum_{i=1}^n I(X;Y_{A\cap S_i})\le\sum_{i=1}^n\big(R+|A\cap S_i|\,\delta\big)=nR+|A|\,\delta.
\]
Since $n$ is an integer, for every $A \subseteq [T]$,
\[
n \ge \left\lceil \frac{I(X;Y_A) - |A| \, \delta}{R} \right\rceil,
\]
which gives (a).

\textbf{(b)} We show that every group $S$ with $V_S(R)\le\delta$ satisfies \eqref{eq:necessary}. Let $K$ attain $V_S(R)$, which exists by Lemma~\ref{lem:exist}, and let $A\subseteq S$. Since $U$ depends only on $X$,
\[
I_K(U;Y_A) \le I_K(U;X).
\]
Since the labels are conditionally independent given $X$,
\[
I_K(X;Y_A \mid U) \le \sum_{j \in A} I_K(X;Y_j \mid U).
\]
It follows that
\[
I(X;Y_A) = I_K(U;Y_A) + I_K(X;Y_A \mid U) \le I_K(U;X) + \sum_{j \in A} \ell_j(K) \le R + |A| \, \delta.
\]
Every partition allowed in \eqref{eq:Lpartition} is thus also allowed in \eqref{eq:Nunder}, which gives (b).

\textbf{(c)} Let $\mathcal{W}$ attain the minimum in \eqref{eq:Nover}. Take the encoder $K_w$ for each $w\in\mathcal{W}$, and a dedicated encoder for each task $j\in B_{\mathcal{W}}(\delta,R)$. By \eqref{eq:V^T(R)=max}, the dedicated encoder has the loss
\[
V_{\{j\}}(R) \le V^{(T)}(R) \le \delta.
\]
This library thus reaches the target for every task with $\overline N(\delta,R)$ encoders, which gives (c).

\textbf{(d)} Every encoder $K^A_R$ is an encoder $K_w \in \mathcal{K}_R$. Every choice of $\mathcal{A}$ in \eqref{eq:Nlower} is thus also a choice of $\mathcal{W}$ in \eqref{eq:Nover}, which gives (d).

\textbf{(e)} Take $\mathcal{A}=\emptyset$ in \eqref{eq:Nlower}. No encoder $K^A_R$ is available, so every task misses the target and $B_{\emptyset}(\delta,R)=[T]$. Hence
\[
N^{+}(\delta,R) \le |\emptyset| + |B_{\emptyset}(\delta,R)| = T,
\]
which gives (e).

\emph{Independent labels.} Let $Y_1,\dots,Y_T$ be independent functions of $X$. We first show that every group $S$ satisfying \eqref{eq:necessary} also satisfies \eqref{eq:sufficient} for some $w$. Since $I(X;Y_A)=\sum_{j\in A}H(Y_j)$, the left-hand side of \eqref{eq:necessary} is largest when $A$ consists of the tasks in $S$ with $H(Y_j)>\delta$, and \eqref{eq:necessary} becomes
\begin{equation}
\label{eq:packing}
\sum_{j\in S}\max\{H(Y_j)-\delta,\,0\}\le R.
\end{equation}
Let $K_w$ include each task $j\in S$ with $H(Y_j)>\delta$ in $A$ independently with probability $1-\delta/H(Y_j)$. Then $I_{K_w}(U;X)$ is the left-hand side of \eqref{eq:packing}. Task $j$ loses nothing if $j\in A$ and $H(Y_j)$ otherwise, so $\ell_j(K_w)=\min\{H(Y_j),\delta\}\le\delta$. Hence $S$ satisfies \eqref{eq:sufficient}.

Now let $\pi$ attain the minimum in \eqref{eq:Nunder}, and let $\mathcal{W}$ consist of one such $w$ for each group in $\pi$. Then $|\mathcal{W}|\le\underline N(\delta,R)$ and $B_{\mathcal{W}}(\delta,R)=\emptyset$, which gives $\overline N(\delta,R)\le\underline N(\delta,R)$. The two bounds are thus equal.
\end{proof}

The bounds in Theorem~\ref{thm:sharper} can be strictly sharper than those in Theorem~\ref{thm:size}. When the labels are independent functions of $X$, \eqref{eq:packing} turns the choice of groups into bin packing, where task $j$ has size $\max\{H(Y_j)-\delta,0\}$ and each encoder has capacity $R$. For example, three tasks of size $0.6R$ need three encoders, since no two of them fit into one. Here $\underline N(\delta,R)=3$ is exact, while $N^{-}(\delta,R)=2$ compares the total size $1.8R$ with $R$.

We use $N^{-}(\delta,R)$ and $N^{+}(\delta,R)$ in the main text because even a greedy choice of $A$ and $\mathcal{A}$ yields valid lower and upper bounds (Algorithm~\ref{alg:bounds}). In contrast, $\underline N(\delta,R)$ is a minimum over all partitions of $[T]$, and $\overline N(\delta,R)$ involves distributions over all subsets of $[T]$.

\begin{proof}[Proof of Theorem~\ref{thm:size}]
The inequalities in \eqref{eq:number} are part of \eqref{eq:sharper}. For the equalities, let $Y_1,\dots,Y_T$ be independent functions of $X$ with the same entropy $H(Y_1)>\delta$, and let $R=m(H(Y_1)-\delta)$ for a divisor $m$ of $T$. Taking $A=[T]$ in \eqref{eq:Nlower} gives
\[
N^{-}(\delta,R) \ge \frac{T(H(Y_1)-\delta)}{R} = \frac{T}{m}.
\]
Now let $\mathcal{A}$ split $[T]$ into $T/m$ subsets of $m$ tasks. For each $A\in\mathcal{A}$, the encoder $K^A_R$ outputs nothing with probability $\delta/H(Y_1)$, so every task in $A$ has the loss $\delta$. Hence $\delta\ge V^{(T)}(R)$, $B_{\mathcal{A}}(\delta,R)=\emptyset$, and
\[
N^{+}(\delta,R) \le |\mathcal{A}| = \frac{T}{m}.
\]
The first two inequalities in \eqref{eq:number} thus hold with equality, and $m=1$ gives equality in all three.
\end{proof}

\subsection{Proof of Theorem~\ref{thm:grouplp}}
\label{sec: Proof Gap}

\begin{proof}
Every encoder built from the pool is in $\mathcal{K}_R$, so $\widehat V_S(R)\ge V_S(R)$. For the upper bound, we show that the gap is at most the average violation over the posteriors of the best encoder.

Let $(\lambda,\mu,\nu)$ be the optimal solution of \eqref{eq:dual} that defines $\Delta$, and let $K$ attain $V_S(R)$, which exists by Lemma~\ref{lem:exist}. The posteriors $P_{X|U=m}$ of $K$ average to $P_X$, but they need not be in the pool. We have
\[
\begin{aligned}
\widehat V_S(R)-V_S(R)
&\overset{\mathrm{(a)}}{=}\sum_{x\in\mathcal{X}}\nu(x)\,P_X(x)-V_S(R)-\mu R\\
&\overset{\mathrm{(b)}}{\le}\sum_{x\in\mathcal{X}}\nu(x)\,P_X(x)-\sum_{j\in S}\lambda_j\,\ell_j(K)-\mu\,I_K(U;X)\\
&\overset{\mathrm{(c)}}{=}\sum_{m}P_U(m)\,\Delta(P_{X|U=m})\\
&\overset{\mathrm{(d)}}{\le}\max_{q\in\mathcal{P}(\mathcal{X})}\Delta(q).
\end{aligned}
\]
Here (a) is strong duality, and (b) holds since $\ell_j(K)\le V_S(R)$ for every $j\in S$, $\sum_{j\in S}\lambda_j=1$, and $I_K(U;X)\le R$. Averaging \eqref{eq:reduced} over the posteriors of $K$ and using \eqref{eq:linear} gives (c), and (d) holds since an average is at most the maximum. The maximum is attained, since $\Delta$ is continuous on the compact set $\mathcal{P}(\mathcal{X})$. This proves \eqref{eq:gap}.

Now let each step add a maximizer of $\Delta(q)$ to the pool. For every $\varepsilon>0$, Lemma~\ref{lem:finite} shows that at most $N_\varepsilon$ steps have $\max_q\Delta(q)\ge\varepsilon$. Hence $\max_q\Delta(q)\to0$, and \eqref{eq:gap} gives $\widehat V_S(R)\to V_S(R)$.
\end{proof}

\subsection{Proof of Theorem~\ref{thm:reuse}}
\label{sec: Proof Reuse}

The proof follows the leave-one-out argument for support vector machines \citep{vapnik1995}. Leaving out a data point that is not a support vector does not change the classifier, so this point is still classified correctly. Errors can thus occur only at support vectors. We apply the same idea to tasks, with essential tasks in the role of support vectors.

\begin{proof}[Proof of Theorem~\ref{thm:reuse}]
We leave out each of the $T+1$ tasks in turn, and ask whether the library built for the other $T$ tasks serves it. Let $k'$ be the number of tasks that are not served, that is, whose loss under this library exceeds $\delta$. We show that
\[
\Pr\nolimits_{\mathcal{D}}\Big(\min_{i\in[L']}\ \ell_\tau(K_i)>\delta\Big)\ \overset{\mathrm{(a)}}{=}\ \frac{\mathbb{E}_{\mathcal{D}}[k']}{T+1}\ \overset{\mathrm{(b)}}{\le}\ \frac{\mathbb{E}_{\mathcal{D}}[k]}{T+1}.
\]

\textbf{(a)} Ties in Algorithm~\ref{alg:library} are broken by a rule that does not depend on the order of the tasks, and the $T+1$ tasks are drawn independently from $\mathcal{D}$. Each of them thus has the same probability of not being served as the new task $\tau$. The sum of these probabilities over the $T+1$ tasks is $\mathbb{E}_{\mathcal{D}}[k']$, which gives (a).

\textbf{(b)} Since $V_{\{\tau\}}(R)\le\delta$, the library built for all $T+1$ tasks serves each of them by \eqref{eq:algorithm}. If a task is not essential, leaving it out does not change this library, so the task is still served. Hence $k'\le k$, which gives (b).

Finally, we show by an example that equality in \eqref{eq:generalization} can hold for every $T$. Let $X$ consist of two independent fair bits, and let each task predict one of them, chosen uniformly at random. Let $R=\log2$ and $\delta=0$. Revealing one bit completely uses the whole budget, so the library has one encoder for each bit that some task predicts. A task is essential, and is not served when left out, exactly when no other task predicts the same bit. This has probability $2^{-T}$, so
\[
\Pr \nolimits_{\mathcal{D}}\Big(\min_{i \in [L']}\ \ell_\tau(K_i) > \delta\Big) = 2^{-T} = \frac{\mathbb{E}_{\mathcal{D}}[k]}{T+1}. \qedhere
\]
\end{proof}

\subsection{Proof of Theorem~\ref{thm:reweight}}
\label{sec: Proof Reweight}

The tasks are those of the bird example in Section~\ref{sec: Transfer by Reweighting}. With reweighting, each task takes the color or the shape of each part from the two encoders. Without reweighting, some encoder of a small library must serve a large group of tasks. These tasks disagree on many parts, where some need the color and others the shape. The budget does not cover both, so every disagreement causes a loss.

\begin{proof}[Proof of Theorem~\ref{thm:reweight}]
We first define the tasks. Let $X=(G,X_0,X_1)$, where $G$ is the part shown, $X_0$ is its color, and $X_1$ is its shape. With probability $1-p$, no part is shown, and $G=X_0=X_1=0$. Otherwise, $G$, $X_0$, and $X_1$ are independent and uniform on $[d]$, $[m]$, and $[m]$. Each vector $j=(j_1,\dots,j_d)\in\{0,1\}^d$ gives one task, which needs the color of part $g$ if $j_g=0$ and its shape if $j_g=1$. Its label is $Y_j=(G,X_{j_G})$, with $Y_j=(0,0)$ if no part is shown. For every large $m$, we choose $p$ such that
\[
H(Y_j)=H(G)+p\log m=R.
\]
This is possible, since the entropy is continuous in $p$, zero at $p=0$, and $\log(dm)$ at $p=1$. As $m\to\infty$, $p\le R/\log m\to0$, so $H(G)\to0$ and $p\log m\to R$.

\textbf{(i)} Take the encoders with outputs $U=(G,X_0)$ and $U=(G,X_1)$. Both are labels of tasks, so their information is $R$. For every task $j$, the encoder $K$ with output $U=Y_j$ uses the posteriors of the first encoder for the parts with $j_g=0$, and those of the second for the parts with $j_g=1$. If no part is shown, both encoders have the same posterior. It is thus a reweighting of the two encoders. It satisfies $I_K(U;X)=H(Y_j)=R$ and $\ell_j(K)=0$.

\textbf{(ii)} Take any encoders $K_1,\dots,K_L\in\mathcal{K}_R$, and let each task use the one with the smallest loss. Let $S$ be the largest group of tasks that use the same encoder, and let $K$ be this encoder. Then $|S|\ge2^d/L$. At each part $g$, some tasks in $S$ need the color and the others need the shape. Let $e_g\le\frac12$ be the fraction of tasks on the smaller side, and let $\bar e=\frac1d\sum_{g=1}^d e_g$, which measures how much the group disagrees. We show that
\[
\max_{j\in S}\ \ell_j(K)\ \overset{\mathrm{(a)}}{\ge}\ \bar e\,p\log m,
\qquad
\bar e\ \overset{\mathrm{(b)}}{>}\ \frac12-\sqrt{\frac{\log L}{2d}}\quad\text{for }L\ge2.
\]

\textbf{(a)} Let $U$ be the output of $K$. Consider the two tasks $\mathbf{0}$ and $\mathbf{1}$, one asking for the color of every part and the other for the shape. They need not be in $S$. Every label is a function of $X$, and these two labels together determine $X$. Since $H(X)=H(G)+2p\log m=R+p\log m$,
\[
\ell_{\mathbf{0}}(K)+\ell_{\mathbf{1}}(K)=H(Y_{\mathbf{0}}\mid U)+H(Y_{\mathbf{1}}\mid U)\ge H(X\mid U)\ge H(X)-R=p\log m.
\]
Averaging these two losses gives equal weight to color and shape at each part. To compare this with the average over $S$, note that every label determines $G$, so
\[
\ell_j(K) = H(Y_j \mid U) = H(G \mid U) + \frac pd \sum_{g = 1}^d H(X_{j_g} \mid U, G = g).
\]
At part $g$, averaging over $S$ shifts a weight of $\frac12 - e_g$ toward the more common choice. Since the two conditional entropies differ by at most $\log m$, this can lower the average loss by at most $\frac pd (\frac12 - e_g)\log m$. Hence
\[
\max_{j \in S}\ \ell_j(K) \ge \frac{1}{|S|} \sum_{j \in S}\ell_j(K)\ge\frac12 \, p \log m-\frac{p \log m}{d} \sum_{g=1}^d \Big(\frac12 - e_g \Big) = \bar e \, p \log m.
\]

\textbf{(b)} Draw a task $J = (J_1,\dots,J_d)$ uniformly from $S$. Then $H(J) = \log|S|$ and $H(J_g) = h(e_g)$, where $h$ is the binary entropy function. Since $h$ is concave and $h'' \le -4$,
\[
\log2 - \frac{\log L}{d} \le \frac{H(J)}{d} \le \frac1d \sum_{g=1}^d h(e_g) \le h(\bar e) \le \log2 - 2 \Big(\frac12 - \bar e \Big)^2.
\]
The last inequality is strict unless $\bar e = \frac12$. This gives (b), which is clear for $\bar e = \frac12$, since $L \ge 2$.

We now prove the two claims in (ii). If $L < 2^d$, the group $S$ contains two different tasks, so $\bar e > 0$, and (a) gives $\ell_j(K) > 0$ for some $j \in S$. Hence $\ell_j(K)=0$ for every task requires $2^d$ encoders. For the bound, let $2 \le L < 2^d$, since its right-hand side is negative for $L \ge 2^d$. There are finitely many such $L$ and groups $S$. Since (b) is strict and $p \log m \to R$ as $m \to \infty$, a large enough $m$ gives
\[
\max_{j \in [2^d]} \ \min_{i\in[L]} \ \ell_j(K_i) \ge \bar e \, p \log m \ge R \, \bigg(\frac12 - \sqrt{\frac{\log L}{2d}} \bigg)
\]
for all of them.
\end{proof}

\subsection{Proof of Theorem~\ref{thm:transfer} and the Boundary Case}
\label{sec: Proof Transfer}

The pool only grows, so the loss achievable by reweighting never increases for any fixed task. Since new tasks are drawn independently from the same distribution, fine-tuning cannot become more likely, so its probability is at most its average over the recent tasks. Including all earlier tasks, where Theorem~\ref{thm:reuse} covers the existing ones, only raises this average. If every task can be served with some room below $\delta$, each fine-tuning adds a posterior that is far from the pool, and only finitely many posteriors can be added in this way.

\begin{proof}[Proof of Theorem~\ref{thm:transfer}]
Let $\tau_n$ be the $n$-th new task, and let $\mathcal{Q}_n$ be the pool when it arrives. We write $\widehat V_{\{\tau\}}(R;\mathcal{Q}_n)$ for the value of \eqref{eq:groupLP} with this pool. The task $\tau_n$ requires fine-tuning exactly when $\widehat V_{\{\tau_n\}}(R;\mathcal{Q}_n)>\delta$.

We first prove $p_{n+1} \le p_n$. For every $n\ge1$,
\[
\begin{aligned}
p_{n+1}
&=\Pr\nolimits_{\mathcal{D}}\big(\widehat V_{\{\tau_{n+1}\}}(R;\mathcal{Q}_{n+1})>\delta\big)\\
&\overset{\mathrm{(a)}}{\le}\Pr\nolimits_{\mathcal{D}}\big(\widehat V_{\{\tau_{n+1}\}}(R;\mathcal{Q}_n)>\delta\big)\\
&\overset{\mathrm{(b)}}{=}\Pr\nolimits_{\mathcal{D}}\big(\widehat V_{\{\tau_n\}}(R;\mathcal{Q}_n)>\delta\big)=p_n.
\end{aligned}
\]
Here (a) holds since $\mathcal{Q}_n\subseteq\mathcal{Q}_{n+1}$, and a larger pool can only lower the value of \eqref{eq:groupLP}. The pool $\mathcal{Q}_n$ depends only on the tasks that arrived before $\tau_n$. Hence $\tau_n$ and $\tau_{n+1}$ are both independent of $\mathcal{Q}_n$ and have the same distribution, which gives (b).

We next prove \eqref{eq:frequency}. For $1\le m<n$, the number $k_n-k_m$ counts the fine-tunings for $\tau_{m+1},\dots,\tau_n$, and none of $p_{m+1},\dots,p_n$ is smaller than $p_n$. Hence
\[
(n-m)\,p_n\le p_{m+1}+\dots+p_n=\mathbb{E}_{\mathcal{D}}[k_n-k_m],
\]
which is the first inequality. For the second, we start with the first new task. Here $k_1$ is the number $k$ in Theorem~\ref{thm:reuse}, so \eqref{eq:between} and Theorem~\ref{thm:reuse} give
\[
p_1\le\Pr\nolimits_{\mathcal{D}}\Big(\min_{i\in[L']}\ \ell_{\tau_1}(K_i)>\delta\Big)\le\frac{\mathbb{E}_{\mathcal{D}}[k_1]}{T+1}.
\]
Since none of $p_1, \dots, p_m$ is smaller than $p_m$,
\[
(T+m)\,p_m\le(T+1)\,p_1+p_2+\dots+p_m\le\mathbb{E}_{\mathcal{D}}[k_1]+p_2+\dots+p_m=\mathbb{E}_{\mathcal{D}}[k_m].
\]
The average of $p_{m+1},\dots,p_n$ is at most $p_m$, so
\[
\frac{\mathbb{E}_{\mathcal{D}}[k_n-k_m]}{n-m} \le p_m \le\frac{\mathbb{E}_{\mathcal{D}}[k_m]}{T+m}.
\]
The ratio $\mathbb{E}_{\mathcal{D}}[k_n]/(T+n)$ is a weighted average of the two outer terms, with weights $\frac{n-m}{T+n}$ and $\frac{T+m}{T+n}$. It is thus at least the smaller one, which is the second inequality.

Now suppose that $\sup_\tau V_{\{\tau\}}(R)<\delta$, and let $\eta=\delta-\sup_\tau V_{\{\tau\}}(R)$. If a new task $\tau$ requires fine-tuning, then \eqref{eq:transfergap} gives
\[
\max_{q\in\mathcal{P}(\mathcal{X})}\Delta(q)\ge\widehat V_{\{\tau\}}(R)-V_{\{\tau\}}(R)>\delta-(\delta-\eta)=\eta.
\]
Fine-tuning first adds a maximizer of $\Delta(q)$ to the pool, so this posterior satisfies $\Delta(q)>\eta$ when it is added. By Lemma~\ref{lem:finite}, this happens at most $N_\eta$ times, no matter how many tasks arrive. Hence at most $N_\eta$ new tasks require fine-tuning.

The expected number of fine-tunings among the first $n$ new tasks is $p_1+\dots+p_n$, which is thus at most $N_\eta$ for every $n$. Since $p_n$ never increases, this gives $p_n\le N_\eta/n$. The series $p_1+p_2+\cdots$ also converges, so its part from $\lfloor n/2\rfloor+1$ to $n$ tends to zero. With $m=\lfloor n/2\rfloor$,
\[
p_n\le\frac{p_{m+1}+\dots+p_n}{n-m}\le\frac2n\,\big(p_{m+1}+\dots+p_n\big)=o\Big(\frac1n\Big). \qedhere
\]
\end{proof}

\begin{remark}[Limit of $p_n$ when $\sup_{\tau}V_{\{\tau\}}(R) = \delta$]
\label{rem:boundary}
For every $\eta>0$, the proof still applies to the tasks with $V_{\{\tau\}}(R)\le\delta-\eta$, thus
\[
p_n \le \Pr \nolimits_{\mathcal{D}}(V_{\{\tau\}}(R) > \delta - \eta) + \frac{N_\eta}{n}.
\]
Letting $n\to\infty$ and then $\eta\to0$ gives
\[
\lim_{n \to \infty} p_n \le \Pr \nolimits_{\mathcal{D}} \big(V_{\{\tau\}}(R) = \delta \big).
\]
Hence $p_n \to 0$ still holds if $V_{\{\tau\}}(R) < \delta$ with probability one. This condition cannot be dropped. A task with $V_{\{\tau\}}(R) = \delta$ is served only by an optimal encoder, so fine-tuning adds the exact posteriors of such an encoder to the pool, and these may differ from task to task.

For example, let $X=(X_1, X_2)$ consist of two independent fair bits, and let $R = \log2$. Task $w$ needs $X_1$ with probability $w$ and $X_2$ with probability $1-w$. Its label tells which bit is needed and gives a noisy copy of it, where the noise flips the bit with a fixed probability in $(0, \frac12)$. Every encoder in $\mathcal{K}_R$ satisfies $H(X_1 \mid U) + H(X_2 \mid U) \ge \log2$, so the task has to split the budget between the two bits. The entropy of a noisy copy is a strictly convex function of the entropy of the bit \citep{wyner1973}. Hence every output $m$ of an optimal encoder has the same $H(X_1 \mid U=m)$, and this value strictly decreases in $w$. Different tasks thus need different posteriors, and a finite pool contains those of finitely many tasks. If $w$ is uniform on $[\frac13, \frac23]$, every new task requires fine-tuning, so $p_n = 1$ for every $n$. Here $V_{\{\tau\}}(R) = \delta$ holds for every task if each label is left blank with a suitable probability, which only scales the loss of the task.
\end{remark}

\section{Algorithmic Details}
\label{sec: Algorithmic Details}

\subsection{Choosing the Centers}
\label{sec: Choosing the Centers}

The centers are computed from the sharing costs alone. For a given $\rho\ge0$, we say that a center $c$ covers task $j$ if $\gamma_{jc}\le\rho$. By \eqref{eq:radius}, $\rho^*_L$ is the smallest $\rho$ for which $L$ centers cover all tasks.

The fewest centers that cover all tasks at a given $\rho$ are found by the set cover problem
\begin{equation}\label{eq:cover}
\begin{aligned}
\min_{z\in\{0,1\}^T}\ &\sum_{c\in[T]}z_c\\
\text{s.t.}\quad &\sum_{c:\,\gamma_{jc}\le\rho}z_c\ge1,\quad j\in[T],
\end{aligned}
\end{equation}
where $z_c=1$ means that task $c$ is a center. A larger $\rho$ never requires more centers, and $\rho^*_L$ is one of the $T^2$ values $\gamma_{jc}$. A binary search over these values thus finds $\rho^*_L$ as the smallest $\rho$ for which the optimal value of \eqref{eq:cover} is at most $L$. This takes $O(\log T)$ integer programs with $T$ binary variables each.

Several sets of centers may attain $\rho^*_L$. Among them, we choose the one with the smallest total cost $\sum_{j\in[T]}\min_{c\in C}\gamma_{jc}$, so that the tasks are also close to their centers on average.

Theorem~\ref{prop:group} holds for every set of at most $L$ centers, with $\rho^*_L$ replaced by the largest cost from a task to its center. For a large number of tasks, the centers can therefore also be selected greedily, by repeatedly adding the task that is farthest from the current centers \citep{gonzalez1985}.

\subsection{Computing \texorpdfstring{$N^{-}(\delta,R)$ and $N^{+}(\delta,R)$}{the Bounds on the Number of Encoders}}
\label{sec: Computing the Bounds}

Both $N^{-}(\delta,R)$ and $N^{+}(\delta,R)$ are optimized over subsets of the tasks. Algorithm~\ref{alg:bounds} builds these subsets greedily, adding one task at a time. The values it returns still bound $L^*(\delta,R)$ from below and above, because $N^{-}(\delta,R)$ is a maximum over the subsets and $N^{+}(\delta,R)$ is a minimum. Algorithm~\ref{alg:library} uses these values in all experiments except E1.1, and \eqref{eq:algorithm} then holds with them.

To make $N^{-}(\delta,R)$ large, we look for tasks that together need a lot of information. When task $j$ joins $A$, the amount $I(X;Y_A)-|A|\,\delta$ that the tasks need changes by
\[
I(X;Y_j\mid Y_A)-\delta.
\]
The first term is the information that $Y_j$ adds to the labels already in $A$, and the second is the loss that task $j$ may have. We therefore keep adding the task that brings the most new information, and stop when it brings at most $\delta$.

To make $N^{+}(\delta,R)$ small, we look for encoders that each serve many tasks. Recall from Section~\ref{sec: Grouping the Tasks} that the encoder $K^A_R$ outputs sampled labels $\widetilde Y_A$ with probability $p_A=\min\{1,R/I(X;Y_A)\}$ and nothing otherwise. Task $j$ loses $I(X;Y_j\mid\widetilde Y_A)$ in the first case and all of $I(X;Y_j)$ in the second, so
\begin{equation}\label{eq:label-loss}
\ell_j(K^A_R)=p_A\,I(X;Y_j\mid\widetilde Y_A)+(1-p_A)\,I(X;Y_j).
\end{equation}
We say that $A$ serves task $j$ if $\ell_j(K^A_R)\le\delta$. Let $B$ be the set of tasks that still need an encoder, which is $[T]$ at the start. We grow $A$ from the empty set, each time adding the task that lets $A$ serve the most tasks in $B$, and breaking ties by the smallest total loss. The best $A$ found along the way gives one encoder, and the tasks it serves leave $B$. We repeat this until no encoder found in this way serves two tasks in $B$. Each task still in $B$ then receives a dedicated encoder.

\begin{algorithm}[H]
\caption{Computing $N^{-}(\delta,R)$ and $N^{+}(\delta,R)$}
\label{alg:bounds}
\begin{algorithmic}[1]
\Require $P_X$, $\{P_{Y_j|X}\}_{j\in[T]}$, $R$, $\delta$
\State $A\gets\emptyset$
\While{$\max_{j\notin A}I(X;Y_j\mid Y_A)>\delta$}
  \State $A\gets A\cup\{\arg\max_{j\notin A}I(X;Y_j\mid Y_A)\}$
\EndWhile
\State $N^{-}(\delta,R)\gets$ value of \eqref{eq:Nlower} at $A$
\State $B\gets[T]$, $n\gets0$
\While{the greedy $A$ serves at least two tasks in $B$}
  \State $n\gets n+1$, $A_n\gets A$
  \State $B\gets B\setminus\{j:\ A_n \text{ serves task } j\}$
\EndWhile
\State $N^{+}(\delta,R)\gets n+|B|$, the value of \eqref{eq:Nlower} at $A_1,\dots,A_n$
\State \Return $N^{-}(\delta,R)$, $N^{+}(\delta,R)$
\end{algorithmic}
\end{algorithm}

\subsection{Column Generation}
\label{sec: Column Generation}

We detail how the encoder of a group $S$ is computed in Section~\ref{sec: Computing the Encoder of a Group}. Each step first solves the linear program \eqref{eq:groupLP}, which gives the current encoder and the dual solution $(\lambda,\mu,\nu)$ that defines $\Delta$. It then searches for posteriors with a large violation $\Delta(q)$ and adds them to the pool. We now explain this search and when to stop.

The search improves a posterior $q$ step by step. Let $P^q_{Y_j}$ be the distribution of $Y_j$ when $X\sim q$. For every $q'\in\mathcal{P}(\mathcal{X})$,
\[
I_{q'}(X;Y_j)\le\sum_{x\in\mathcal{X}}q'(x)\,D_{\mathrm{KL}}\big(P_{Y_j|X=x}\,\big\|\,P^q_{Y_j}\big),
\]
with equality at $q'=q$. Using this bound in \eqref{eq:reduced} gives a lower bound on $\Delta(q')$ that equals $\Delta(q)$ at $q'=q$. We replace $q$ by the maximizer of this lower bound, which has a closed form,
\begin{equation}
\label{eq:update}
q^{\mathrm{new}}(x)\ \propto\ P_X(x)\exp\bigg\{\frac1\mu\Big[\nu(x)-\sum_{j\in S}\lambda_j\,D_{\mathrm{KL}}\big(P_{Y_j|X=x}\,\big\|\,P^q_{Y_j}\big)\Big]\bigg\}.
\end{equation}
Hence $\Delta(q^{\mathrm{new}})\ge\Delta(q)$, and repeating \eqref{eq:update} never decreases the violation. If $\mu=0$, then $\Delta$ is convex and attains its maximum at a point mass. Every point mass is in the pool, so $\max_q\Delta(q)=0$ and the current encoder is optimal.

The update \eqref{eq:update} has the same form as the iterative algorithm for the information bottleneck \citep{tishby1999}. Here it only finds new posteriors, and their weights are chosen by the linear program. Since $\Delta$ may have several local maxima, we repeat \eqref{eq:update} from many starting points. These are the posteriors of the current encoder, the posteriors $P_{X|Y_j=y}$ of the labels, slightly smoothed point masses, and random distributions. We then add several of the posteriors with the largest violations at once, which reduces the number of steps.

To decide when to stop, we use Theorem~\ref{thm:grouplp}. At every step, $\widehat V_S(R)-\max_q\Delta(q)$ is a lower bound on $V_S(R)$. Let $\widehat\Delta$ be the largest violation found from all starting points. Algorithm~\ref{alg:column} keeps the largest value of $\widehat V_S(R)-\widehat\Delta$ obtained so far and stops when its difference from $\widehat V_S(R)$ is at most a prescribed tolerance $\varepsilon>0$. The algorithm takes finitely many steps, since every earlier step adds a posterior with $\Delta(q)>\varepsilon$, and Lemma~\ref{lem:finite} allows only finitely many of them.

For every pool, the value $\widehat V_S(R)$ is the loss of an actual encoder, so every group with $\widehat V_S(R) \le \delta$ reaches the target. If the search finds a global maximizer at every step, the returned encoder has loss at most $V_S(R) + \varepsilon$. Every dedicated encoder then has a loss of at most $V^{(T)}(R) + \varepsilon$, so Algorithm~\ref{alg:library} satisfies \eqref{eq:algorithm} whenever $\varepsilon \le \delta-V^{(T)}(R)$. If $\delta = V^{(T)}(R)$, it takes $\varepsilon=0$, that is, the optimal encoders from Lemma~\ref{lem:exist}.

\begin{algorithm}[H]
\caption{Computing the encoder of a group}
\label{alg:column}
\begin{algorithmic}[1]
\Require $P_X$, $\{P_{Y_j|X}\}_{j\in S}$, $R$, $\{q_m\}_{m\in[M]}$, $\varepsilon$
\State $\widetilde V\gets0$
\Repeat
  \State Solve \eqref{eq:groupLP} for $\widehat V_S(R)$ and $(\lambda,\mu,\nu)$
  \State \textbf{if} $\mu=0$ \textbf{then break}
  \State Repeat \eqref{eq:update} from every starting point
  \State $\widehat\Delta\gets$ the largest violation found
  \State $\widetilde V\gets\max\{\widetilde V,\ \widehat V_S(R)-\widehat\Delta\}$
  \State \textbf{if} $\widehat V_S(R)-\widetilde V>\varepsilon$ \textbf{then} add the best posteriors to the pool
\Until{$\widehat V_S(R)-\widetilde V\le\varepsilon$}
\State \Return the current encoder
\end{algorithmic}
\end{algorithm}

\renewcommand{\topfraction}{0.9}
\renewcommand{\bottomfraction}{0.8}
\renewcommand{\textfraction}{0.07}
\renewcommand{\floatpagefraction}{0.85}
\setlength{\floatsep}{24pt}

\section{Experimental Details and Additional Results}
\label{sec: Experimental Details}

\subsection{Settings}
\label{sec: Details Settings}

Table~\ref{tab: settings} lists the settings of all experiments. Every encoder is computed by Algorithm~\ref{alg:column}, with the tolerance $\varepsilon=10^{-4}$ in E1 and $\varepsilon=5\times10^{-4}$ in E2 and E3.

\begin{table}[htbp]
\centering
\caption{Settings of the experiments.}
\label{tab: settings}
\smallskip
\small
\setlength{\tabcolsep}{5pt}
\begin{tabular}{@{}llllll@{}}
\toprule
Experiment & $|\mathcal{X}|$ & Tasks & Budget $R$ & Target $\delta$ & Repetitions \\
\midrule
E1.1, example & $64$ & $10$ & $\log2$ & $280$ values in $(0,0.7]$ & one problem \\
E1.1, random & $16$ & $8$ & in $[0.5,1.4]$ & $25$ values & $300$ problems \\
E1.2 & $8$ & $T=3,\dots,32$ & $\log2$ & $0.2$ & $200$ draws per $T$ \\
E1.3 & $8$ & $8$ existing, $1000$ new & $\log2$ & $0.2$ & $100$ sequences \\
\addlinespace
E2, CUB-200-2011 & $64$ & $28$ & $2\log2$ & $25$ values & $5$ seeds \\
E2, Census & $64$ & $20$ & $2\log2$ & $25$ values & $5$ seeds \\
\addlinespace
E3, CUB-200-2011 & $64$ & $20$ existing, $130$--$137$ new & $2\log2$ & $0.03$ & $10$ runs \\
E3, Census & $64$ & $20$ existing, $59$--$60$ new & $2\log2$ & $0.05$ & $10$ runs \\
\bottomrule
\end{tabular}
\end{table}

\subsubsection*{Tasks in E1} In the example of E1.1, $X$ consists of $6$ independent bits, which equal $1$ with probabilities $0.5$, $0.4$, $0.32$, $0.25$, $0.18$, and $0.12$. Six tasks each predict one bit. Two tasks predict noisy copies of the first and the third bit, which are flipped with probability $0.1$. The last two tasks ask whether the first two bits are both $1$, and whether the third and the fourth are. We compute $L^*(\delta,R)$ numerically by solving \eqref{eq:group} for all groups of tasks with Algorithm~\ref{alg:column}. In the example, the lower bound $\underline N(\delta,R)$ in Theorem~\ref{thm:sharper} has the same value at every target, which proves that these values of $L^*(\delta,R)$ are exact. In the random problems, $R$ and the targets are drawn at random, and the labels have $2$ to $4$ classes. The tasks are variations of three base tasks in $200$ problems, half of them with noisy labels, and unrelated in the other $100$.

In E1.2 and E1.3, each task is a yes-or-no question about $X$. A task is drawn by choosing one of the $b$ base tasks uniformly and flipping its answer for each value of $X$ independently with probability $0.05$. Since $X$ takes $8$ values, there are only $2^8=256$ such questions. The probabilities in Figures~\ref{fig: theory}(b) and~\ref{fig: theory}(c) are thus computed exactly for every library and pool, and then averaged over the repetitions in Table~\ref{tab: settings}. Leaving out each of the $T+1$ tasks in turn gives $k$. The library for all $33$ tasks at $T=32$ has $7.3$, $9.6$, and $12.6$ encoders on average for $b=5$, $10$, and $20$. Since a yes-or-no label needs at most $\log2$ nats, $V_{\{\tau\}}(R)=0<\delta$ for every task, so Theorem~\ref{thm:transfer} gives $p_n = o(1/n)$ in E1.3.

\subsubsection*{Data in E2 and E3} CUB-200-2011 has $5994$ training and $5794$ test photographs, represented by their DINOv2 ViT-S/14 features. Each task in E2 predicts a group of attributes, and each task in E3 asks for one attribute. Census contains the adults in California from the 2018 American Community Survey, with $80\%$ of them for training. We quantize $X$ to $64$ values by $k$-means, and estimate $P_X$ and $P_{Y_j|X}$ from the training data. The losses are computed under this estimate, except on the test data in E2.5. E3 uses all tasks with $V_{\{j\}}(R)\le\delta<I(X;Y_j)$, as assumed in Sections~\ref{sec: The Full Algorithm} and~\ref{sec: Generalization and Transfer to New Tasks}. Their number varies slightly with the random seed of $k$-means, and Figure~\ref{fig: serving} shows the first $130$ and $59$ new tasks, which arrive in every run. In Figures~\ref{fig: serving}(c) and~\ref{fig: serving}(g), the new tasks of all runs are sorted by $\min_j\gamma_{\tau j}$ over all earlier tasks $j$, existing or new. Figures~\ref{fig: serving}(d) and~\ref{fig: serving}(h) also include the runs of E3.3 that start from $10$, $20$, and $40$ existing tasks on CUB-200-2011, and from $10$, $20$, and $30$ on Census.

\subsubsection*{Methods in E2} Pairwise affinity predicts the loss of a task in a larger group by the average of its losses in the pairs, and chooses the groups with the smallest predicted largest loss. Clustering applies $k$-means to the encoders of the single tasks. Average-loss training alternates between assigning every task to its best encoder and recomputing the encoders, whose number is thus not counted in Table~\ref{tab: budgets}. Pairwise affinity and clustering keep the best of $50$ and $20$ random starts, and average-loss training the best of $4$ random starts and the groupings of the other three methods. In E2.1, the targets are evenly spaced from $V^{(T)}(R)$ to $V^{(1)}(R)$, and these methods increase $L$ until every task reaches the target. For the sharing gap and E2.2, we run Algorithm~\ref{alg:library} for $101$ targets, and keep the library of at most $L$ encoders with the smallest largest loss.

\subsection{Building a Library}
\label{sec: Details Building}

\subsubsection*{E2.3: The Two Stages}

We run each stage of Algorithm~\ref{alg:library} alone (Table~\ref{tab: budgets}). Grouping alone computes the fewest encoders, but the library is larger, with $4.8$ instead of $3.9$ encoders on Census at $R=2\log2$. Merging alone needs about as many encoders as Algorithm~\ref{alg:library}, but computes $756$ encoders instead of $14$ on CUB-200-2011. Merging thus keeps the library small, and grouping keeps the computation low.

\begin{table}[htbp]
\centering
\caption{Encoders needed and computed at three budgets, averaged over the targets.}
\label{tab: budgets}
\smallskip
\small
\begin{tabular}{@{}lcccccc@{}}
\toprule
& \multicolumn{3}{c}{CUB-200-2011} & \multicolumn{3}{c}{Census} \\
\cmidrule(lr){2-4}\cmidrule(l){5-7}
Budget $R$ & $\log2$ & $2\log2$ & $3\log2$ & $\log2$ & $2\log2$ & $3\log2$ \\
\midrule
\multicolumn{7}{@{}l}{\textit{Encoders needed}} \\
Algorithm~\ref{alg:library} & $2.4$ & $2.8$ & $3.1$ & $4.1$ & $3.9$ & $3.6$ \\
Grouping stage only & $2.6$ & $3.2$ & $4.4$ & $4.7$ & $4.8$ & $4.4$ \\
Merging stage only & $2.5$ & $2.8$ & $3.0$ & $4.2$ & $3.9$ & $3.6$ \\
Pairwise affinity & $3.4$ & $4.0$ & $4.7$ & $5.0$ & $5.4$ & $4.8$ \\
Clustering & $3.7$ & $5.5$ & $6.0$ & $5.3$ & $5.8$ & $4.9$ \\
Average-loss training & $6.9$ & $8.2$ & $7.6$ & $6.8$ & $5.3$ & $4.4$ \\
\addlinespace
\multicolumn{7}{@{}l}{\textit{Encoders computed}} \\
Algorithm~\ref{alg:library} & $7$ & $14$ & $37$ & $24$ & $31$ & $30$ \\
Grouping stage only & $4$ & $6$ & $9$ & $9$ & $9$ & $8$ \\
Merging stage only & $756$ & $756$ & $755$ & $375$ & $375$ & $376$ \\
Pairwise affinity & $412$ & $414$ & $416$ & $218$ & $221$ & $219$ \\
Clustering & $34$ & $37$ & $38$ & $31$ & $33$ & $30$ \\
\bottomrule
\end{tabular}
\end{table}

\subsubsection*{E2.4: Other Budgets}

Table~\ref{tab: budgets} also repeats E2.1 with $R=\log2$ and $R=3\log2$. Algorithm~\ref{alg:library} again needs the fewest encoders among the four methods. It needs $18\%$ to $33\%$ fewer than the best existing method.

\subsubsection*{E2.5: Test Data}

Table~\ref{tab: test} repeats E2.2 on the test data. Algorithm~\ref{alg:library} again gives the worst task the smallest loss for every $L$. For $L=2,\dots,8$, it lowers the largest loss of average-loss training by $0.036$ nats on CUB-200-2011 and $0.042$ nats on Census, while the average loss is $0.024$ and $0.008$ nats higher. For the libraries of Algorithm~\ref{alg:extend} in E3, the largest loss on the test data is $0.033$ on CUB-200-2011 and $0.050$ on Census, close to the targets $0.03$ and $0.05$.

\begin{table}[htbp]
\centering
\caption{Largest loss of a task on the test data for a library with $L$ encoders at $R=2\log2$.}
\label{tab: test}
\smallskip
\small
\begin{tabular}{@{}lcccccccc@{}}
\toprule
Number of encoders $L$ & $1$ & $2$ & $3$ & $4$ & $5$ & $6$ & $7$ & $8$ \\
\midrule
\multicolumn{9}{@{}l}{\textit{CUB-200-2011}} \\
Algorithm~\ref{alg:library} & $0.256$ & $0.210$ & $0.189$ & $0.183$ & $0.178$ & $0.176$ & $0.176$ & $0.176$ \\
Pairwise affinity & $0.256$ & $0.242$ & $0.225$ & $0.193$ & $0.181$ & $0.178$ & $0.178$ & $0.177$ \\
Clustering & $0.256$ & $0.210$ & $0.210$ & $0.197$ & $0.194$ & $0.188$ & $0.187$ & $0.187$ \\
Average-loss training & $0.302$ & $0.244$ & $0.244$ & $0.220$ & $0.213$ & $0.213$ & $0.194$ & $0.208$ \\
\addlinespace
\multicolumn{9}{@{}l}{\textit{Census}} \\
Algorithm~\ref{alg:library} & $0.195$ & $0.139$ & $0.089$ & $0.059$ & $0.049$ & $0.031$ & $0.030$ & $0.026$ \\
Pairwise affinity & $0.195$ & $0.151$ & $0.123$ & $0.104$ & $0.094$ & $0.089$ & $0.069$ & $0.042$ \\
Clustering & $0.195$ & $0.165$ & $0.140$ & $0.117$ & $0.094$ & $0.078$ & $0.064$ & $0.040$ \\
Average-loss training & $0.376$ & $0.241$ & $0.188$ & $0.092$ & $0.071$ & $0.042$ & $0.048$ & $0.034$ \\
\bottomrule
\end{tabular}
\end{table}

\subsection{Serving New Tasks}
\label{sec: Details Serving}

\subsubsection*{E3.3: Other Settings}

Table~\ref{tab: serving} repeats E3.1 with other numbers of existing tasks, targets, and budgets, and $40$ new tasks. Algorithm~\ref{alg:extend} always changes the library least often among the three methods, and serves $69\%$ to $91\%$ of the new tasks without changing it. With more existing tasks, it changes even less often, in line with E1.2.

\begin{table}[htbp]
\centering
\caption{Number of library changes after $40$ new tasks. Each row changes one quantity in the setting of E3.1, where two values refer to CUB-200-2011 and Census.}
\label{tab: serving}
\smallskip
\small
\setlength{\tabcolsep}{5pt}
\begin{tabular}{@{}lcccccc@{}}
\toprule
& \multicolumn{3}{c}{CUB-200-2011} & \multicolumn{3}{c}{Census} \\
\cmidrule(lr){2-4}\cmidrule(l){5-7}
& Algorithm~\ref{alg:extend} & \shortstack{Reuse\\or add} & \shortstack{Without\\reweighting} & Algorithm~\ref{alg:extend} & \shortstack{Reuse\\or add} & \shortstack{Without\\reweighting} \\
\midrule
Setting of E3.1 & $8.0$ & $14.3$ & $18.2$ & $5.2$ & $12.6$ & $16.3$ \\
\addlinespace
$10$ existing tasks & $9.1$ & $15.7$ & $19.8$ & $7.9$ & $14.3$ & $19.4$ \\
$40$ / $30$ existing tasks & $5.7$ & $12.1$ & $15.5$ & $3.5$ & $11.7$ & $14.7$ \\
\addlinespace
$\delta=0.02$ / $0.03$ & $9.4$ & $18.6$ & $22.6$ & $6.5$ & $14.2$ & $18.3$ \\
$\delta=0.05$ / $0.08$ & $6.7$ & $10.2$ & $12.7$ & $5.1$ & $9.8$ & $13.4$ \\
\addlinespace
$R=\log2$ & $12.4$ & $18.3$ & $21.2$ & $10.7$ & $17.2$ & $20.4$ \\
$R=3\log2$ & $5.2$ & $9.6$ & $12.3$ & $4.0$ & $9.5$ & $13.3$ \\
\bottomrule
\end{tabular}
\end{table}

\subsubsection*{E3.4: Forgetting and Computation}

Algorithm~\ref{alg:extend} fine-tunes an encoder for its whole group together with the new task. Fine-tuning it for the new task alone leaves $70\%$ of all tasks on CUB-200-2011 and $61\%$ on Census above $\delta$. Rebuilding the library with Algorithm~\ref{alg:library}, at most once every $10$ new tasks, computes $25$ and $34$ times as many encoders as Algorithm~\ref{alg:extend}.

\end{document}